%% file: main.tex
\documentclass[10pt,twocolumn,letterpaper]{article}

\usepackage{wacv}              

\input{preamble}

\usepackage{booktabs}
\usepackage{multirow}
\usepackage{makecell}
\usepackage{xcolor}
\usepackage[table]{xcolor}
\usepackage{arydshln}
\usepackage{graphicx}
\usepackage{subcaption}

\usepackage[export]{adjustbox}
\usepackage{pgfplots}
\pgfplotsset{compat=1.18}
\definecolor{wacvblue}{rgb}{0.21,0.49,0.74}
\usepackage[final,pagebackref,breaklinks,colorlinks,allcolors=wacvblue]{hyperref}

\usepackage{orcidlink}
\usepgfplotslibrary{groupplots}

\newcommand{\pparagraph}[1]{\smallskip\noindent\textbf{#1}}
\usepackage{mathtools}
\def\wacvPaperID{220} 
\def\confName{WACV}
\def\confYear{2027}

\title{Product-Level RPC Refinement from Sparse Local Bundle Adjustment for High-Resolution Remote Sensing Imagery}

\author{%
  Xavier Bou\textsuperscript{1} \qquad
  Roger Marí\textsuperscript{2} \qquad
  Gabriele Facciolo\textsuperscript{3,4} \qquad
  Thibaud Ehret\textsuperscript{1}\\[0.4em]
  {\small \textsuperscript{1}AMIAD, France}\\
  {\small \textsuperscript{2}Eurecat, Centre Tecnològic de Catalunya, Barcelona, Spain}\\
  {\small \textsuperscript{3}Université Paris-Saclay, CNRS,
   ENS Paris-Saclay, Centre Borelli, France}\\
  {\small \textsuperscript{4}Institut Universitaire de France, France}%
}

\begin{document}
\maketitle
\input{sec/0_abstract}

\input{sec/1_intro}
\input{sec/2_relatedwork}
\input{sec/3_method}
\input{sec/4_experiments}

\input{sec/5_conclusion}
{
    \small
    \bibliographystyle{ieeenat_fullname}
    \bibliography{main, our_refs, matchers_refs}
}

\clearpage
\maketitlesupplementary
\input{sec/supp_mat}
\end{document}

%% file: preamble.tex
\usepackage{siunitx}
\usepackage{texnames}
\usepackage{bm,bbm}

\usepackage{booktabs}
\usepackage{graphicx}

\usepackage{tikz}
\usetikzlibrary{positioning}
\usetikzlibrary{calc}

\usepackage[percent]{overpic}

\newcolumntype{H}{>{\setbox0=\hbox\bgroup}c<{\egroup}@{}}

%% file: sec/0_abstract.tex
\begin{abstract}
Bundle adjustment is commonly used to refine Rational Polynomial Coefficients (RPCs) in optical satellite imagery. However, the large size of modern satellite products makes exhaustive correspondence extraction across the full image footprint computationally expensive, particularly when using modern learned matchers. Processing products as a dense collection of smaller crops makes individual matching problems tractable, but still requires correspondence extraction throughout the image footprint. Moreover, inaccurate initial RPCs and challenging viewing geometries can result in poor overlap between corresponding crops, further complicating local matching. In this work, we propose a spatially sparse RPC refinement framework that recovers a single corrected RPC model for each satellite product without requiring exhaustive correspondence extraction. We first estimate a global shift-and-scale correction to improve cross-product alignment and ensure sufficient overlap between local regions. Bundle adjustment is then performed independently at a sparse set of spatial locations. We reconcile the gauge ambiguity between the resulting local solutions to obtain spatially consistent geometric corrections, providing a single refined RPC model for each product. Experiments demonstrate that our method handles inaccurate initial RPCs and challenging viewing geometries while achieving accuracy comparable to dense crop-based refinement with a $2.5\times$ reduction in runtime. Our code is available at \textcolor{blue}{\hyperlink{https://github.com/AMIAD-Research/sat-bundleadjust/} {https://github.com/AMIAD-Research/sat-bundleadjust/}}.
\end{abstract}

%% file: sec/1_intro.tex
\vspace{-1.5em}
\section{Introduction}
\label{sec:intro}
 \vspace{-0.75em}
\begin{figure*}[t]
\centering
\includegraphics[
    width=\linewidth,
    trim=0cm 8.25cm 4.35cm 0cm, 
    clip
]{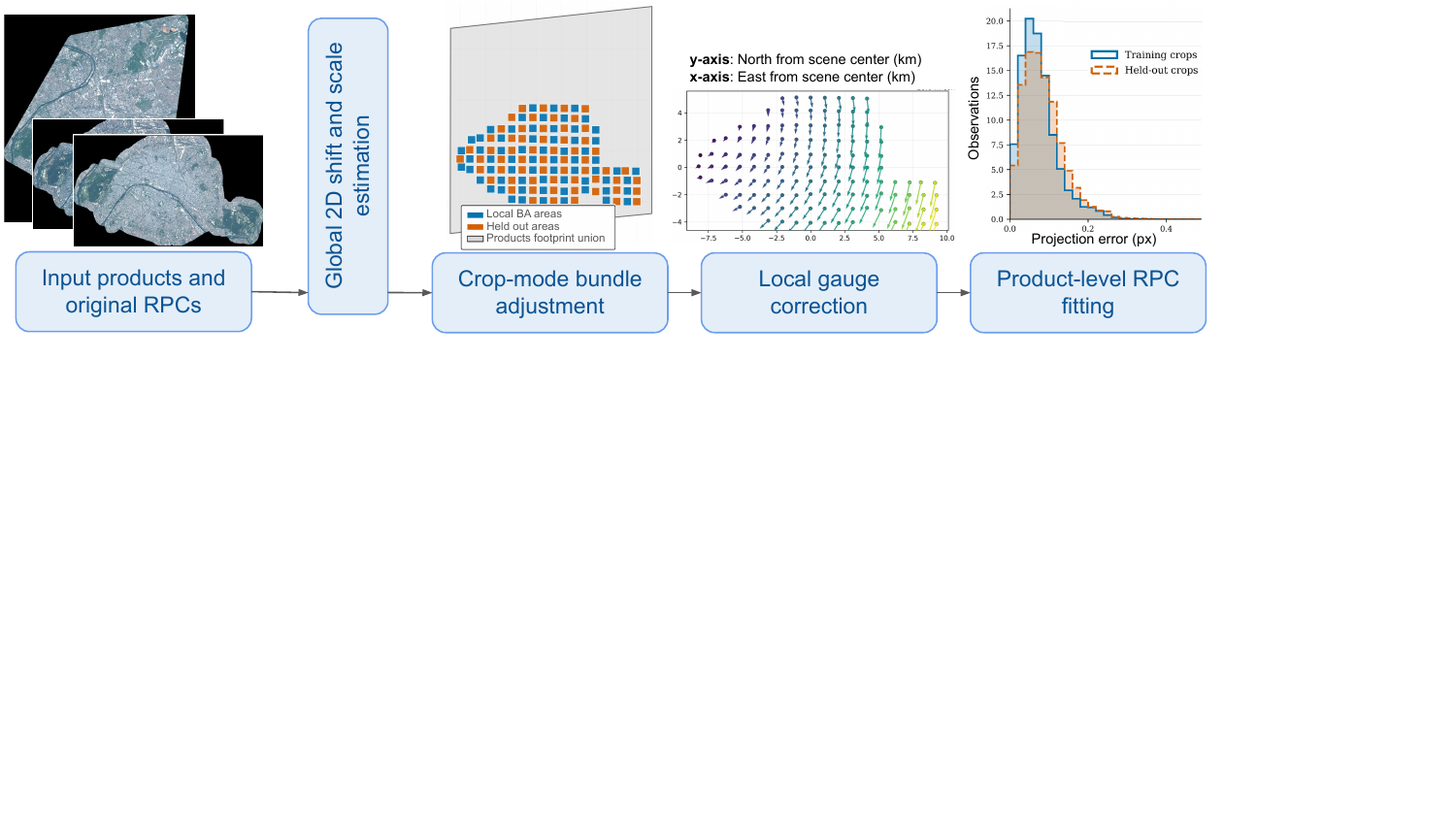}
\caption{
\textbf{Overview of the proposed RPC refinement pipeline.}
Starting from the input products and their initial RPCs, we (1) perform global
shift-and-scale pre-alignment and define a sparse crop grid, (2) independently
refine each crop through BA using XoFTR correspondences, (3) reconcile the
local solutions through gauge correction, and (4) fit a single refined RPC
for each product.
} \vspace{-1.5em}
\label{fig:general_diagram}
\end{figure*}

Rational Polynomial Coefficients (RPCs) are the standard camera model used in many optical satellite products, enabling the projection between 2D image coordinates and 3D world coordinates~\cite{mari2021generic}. While vendor-provided RPCs provide an initial geolocation estimate, their accuracy is often insufficient for geometric and 3D remote sensing applications, such as stereo reconstruction, change detection or registration~\cite{hu2004understanding}. Consequently, RPC refinement is a common step in remote sensing pipelines, where corrected RPC models are estimated from multiple images to improve geometric consistency and localization precision.

Bundle adjustment (BA) is the most widely used approach for RPC refinement in multi-view satellite configurations~\cite{beyer2018ames, leotta2019urban, aati2020optimization, satbav2}. It jointly optimizes camera correction parameters and 3D tie points by minimizing reprojection errors across image correspondences~\cite{triggs1999bundle, grodecki2003block}. Nevertheless, optical satellite images are often extremely large compared to natural images, making exhaustive feature extraction and matching across the full product computationally expensive~\cite{huang2019multiview}. This is particularly problematic with modern learned matchers, whose robustness to challenging cross-view and multi-date imagery comes at a substantially higher computational cost~\cite{masquil2026diachronic}. 
A natural strategy to circumvent this limitation is to divide the products into smaller crops and perform RPC correction locally. However, exhaustively applying this strategy still requires correspondence extraction over the complete image footprint and produces a large number of independent local corrections that must subsequently be managed. Consequently, exhaustive crop-based RPC refinement remains computationally expensive. Moreover, large initial RPC errors increase the geometric discrepancy between corresponding image regions, making reliable local matching increasingly difficult~\cite{noh2018automatic}. This issue is further exacerbated by large differences in viewing geometry, for which corresponding regions may exhibit substantial displacement, scale variation, and local geometric distortions.
For this reason, crops selected according to the initial RPC geometry may have little or no overlap, preventing reliable correspondence extraction and subsequent bundle adjustment.

In this work, we propose a spatially sparse RPC refinement framework that
recovers a single corrected RPC per satellite product without exhaustive
correspondence extraction over its image footprint. Our key observation is that
product-level refinement does not require dense correspondence coverage,
provided that the local geometric corrections are sufficiently distributed.
We first estimate a global shift-and-scale alignment to improve crop overlap
despite inaccurate initial RPCs and challenging viewing geometries. We then
perform BA on a sparse grid of crops, reducing correspondence extraction and
runtime. Finally, we reconcile the gauge ambiguity between independent local BA
solutions, preserving cross-product coherence, and fit a single refined RPC per
product.

\begin{itemize}
 \item We propose a spatially sparse RPC refinement framework that recovers a single corrected RPC model per product from bundle adjustment performed only at a small set of image regions, avoiding exhaustive correspondence extraction over the complete image footprint. 
\item We introduce a global shift-and-scale alignment that improves overlap between products despite inaccurate initial RPCs and challenging viewing geometries, together with a gauge-reconciliation procedure that makes independent local BA solutions spatially consistent over their intersection, while preserving cross-product coherence.
\item We show that spatially sparse bundle adjustment achieves product-level RPC corrections with accuracy comparable to dense crop-wise refinement while substantially reducing correspondence extraction and overall runtime.
\end{itemize} \vspace{-1em}

%% file: sec/2_relatedwork.tex
\section{Related work}
\label{sec:literature}
 \vspace{-0.75em}
\pparagraph{RPC models.}
A Rational Polynomial Camera (RPC) model is a generic sensor model that describes the geometry of remote sensing imagery independently of the physical sensor design~\cite{satbav2}. It defines mappings between the 3D object space and the 2D image space through (i) a projection function $\mathcal{P}: \mathbb{R}^3 \rightarrow \mathbb{R}^2$ that maps 3D coordinates to pixel coordinates, and (ii) a localization function $\mathcal{L}: \mathbb{R}^2 \times \mathbb{R} \rightarrow \mathbb{R}^3$ that maps an image coordinate and a height hypothesis to a 3D point. These functions are expressed as ratios of cubic polynomials~\cite{grodecki2003block,tao2001sensor} \vspace{-1em}
\begin{equation}
\mathbf{x} = \mathcal{P}(\mathbf{X}) =
\left(
\frac{a(\mathbf{X})}{b(\mathbf{X})},
\frac{e(\mathbf{X})}{f(\mathbf{X})}
\right), \vspace{-0.5em}
\label{eq:rpc_projection}
\end{equation}
where $\mathbf{X}$ and $\mathbf{x}$ denote normalized object- and image-space coordinates, respectively. The polynomials $a$, $b$, $e$, and $f$ each contain 20 coefficients, resulting in 80 coefficients for $\mathcal{P}$ and another 80 for $\mathcal{L}$, in addition to the corresponding normalization offsets and scales~\cite{satbav2}.

\pparagraph{RPC correction methods.}
Vendor-provided RPCs are often affected by geolocation errors due to uncertainties in satellite position and attitude, resulting in geometric inconsistencies across images and degraded 3D reconstruction accuracy~\cite{grodecki2003block,fraser2005bias,tong2010bias}. RPC correction methods mitigate these errors using either absolute or relative geometric information. Absolute correction aligns the camera models to a global geographic reference using ground control points (GCPs)~\cite{tao2001sensor, grodecki2003block,xiong2009generic,tong2010bias} or reference digital elevation models (DEMs)~\cite{cao2019bundle}. In contrast, relative correction aligns the camera models with respect to one another using tie points extracted across overlapping images~\cite{mari2021generic,ban2024rational,satbav2}, enabling automatic refinement without external ground reference data.

RPC correction approaches can further be divided into direct and indirect methods~\cite{mari2021generic}. Direct methods modify the RPC polynomial coefficients themselves~\cite{grodecki2003block,xiong2009generic, wohlfeil2012fully,gong2017relative}, but the large number of parameters can make the estimation sensitive to the number and spatial distribution of available correspondences. Indirect methods instead preserve the original RPC and estimate a low-dimensional transformation composed with its projection. Image-space approaches typically apply a 2D bias correction after RPC projection ~\cite{grodecki2003block,fraser2005bias,dangelo2012dsm}, whereas object-space approaches transform the 3D geometry before projection ~\cite{beyer2018ames,rupnik2016refined,mari2019bundle,mari2021generic}. The latter formulation is adopted by several modern satellite bundle-adjustment pipelines~\cite{beyer2018ames,mari2021generic,satbav2} and forms the basis of the approach considered in this work. 

\pparagraph{Bundle adjustment.}
Bundle adjustment (BA) is the most common indirect approach for multi-view RPC refinement~\cite{grodecki2003block,poli2013block,mari2021generic}. It jointly optimizes camera correction parameters and 3D tie-point coordinates by minimizing reprojection errors~\cite{ba_1999}. Available open-source implementations include VisSat~\cite{zhang2019leveraging}, the \textit{Ames Stereo Pipeline} (ASP)~\cite{beyer2018ames}, and \textit{sat-bundleadjust} (SAT-BA)~\cite{mari2021generic, satbav2}. VisSat locally approximates RPC cameras by perspective models, enabling the use of standard structure-from-motion and multi-view stereo pipelines such as COLMAP~\cite{schoenberger2016sfm, schonberger2016pixelwise}, while ASP and SAT-BA directly optimize corrections composed with the original RPC models.

A critical challenge for satellite BA pipelines is the scale of remote sensing imagery, for which correspondence extraction over full-resolution products can be computationally expensive. Huang and Qin~\cite{huang2019multiview} address large-scale satellite BA through efficient correspondence extraction based on plane rectification and epipolar constraints, together with a memory-efficient global optimization scheme. Other works focus on improving the reliability of the correspondences used for BA: Ling et al.~\cite{ling2020matching} incorporate matching confidence into correspondence selection and optimization, while Ling et al.~\cite{ling2021unified} jointly formulate feature matching and BA such that the two processes constrain one another. More recently, learned matchers have improved robustness to challenging cross-view and multi-date satellite imagery, but at increased computational cost~\cite{masquil2026diachronic}, further motivating strategies that limit unnecessary correspondence extraction. SAT-BA recently improved scalability through efficient RPC optimization and image-pair selection that reduces redundant correspondence extraction~\cite{satbav2}. However, this strategy reduces matching along the image-pair dimension, while correspondence extraction still needs to cover the spatial extent of the selected products.

A natural strategy for processing large products is to divide them into smaller regions and perform RPC refinement locally. While this makes each individual matching problem tractable, exhaustive crop-wise processing still requires correspondence extraction throughout the complete image footprint. Moreover, large initial RPC errors or challenging viewing geometries can result in poor overlap between nominally corresponding crops~\cite{noh2018automatic}, while independent local BA runs produce corrections that may not be directly consistent across the product. Our work addresses these limitations by restricting correspondence extraction and BA to a sparse set of representative image regions. The resulting independent local solutions are then reconciled and used to recover a single corrected RPC for each product.

\begin{table*}[t]
    \centering
    \caption{
        \textbf{Overview of the product-level evaluation scenes.}
        Scenes contain pansharpened Pl\'eiades products, and the sequences span acquisition intervals from
        a single day to five years. The area (in $km^2$) is provided for the intersection and the union of products. \vspace{-0.5em}
    }
    \label{tab:evaluation_scenes}
    \setlength{\tabcolsep}{4.2pt}
    \resizebox{\textwidth}{!}{%
    \begin{tabular}{llcclccc}
        \toprule
        \textbf{Scene} & \textbf{Platform} & \textbf{Products} & \textbf{Acquisition dates}
        & \textbf{Temporal coverage} & \textbf{Span}
        & \makecell{\textbf{Union}\\(km\(^2\))}
        & \makecell{\textbf{Intersection}\\(km\(^2\))} \\
        \midrule

        Strasbourg
        & Pl\'eiades-1A
        & 3
        & \makecell[l]{2022-06-30 (3 products)}
        & 2022-06-30
        & Same day
        & 430.3
        & 406.7 \\ \midrule

        Paris
        & Pl\'eiades-1B
        & 6
        & \makecell[l]{2022-09-25 (2 products)\\
                       2023-05-03 (1 product)\\
                       2023-05-31 (3 products)}
        & 2022-09-25--2023-05-31
        & 8 months
        & 405.4
        & 206.4 \\ \midrule

        Toulouse
        & Pl\'eiades-1A/1B
        & 12
        & \makecell[l]{2018-08-27; 2019-02-22; 2019-07-04\\
                       2020-08-07; 2020-10-17; 2021-03-29\\
                       2022-07-10; 2023-08-10; 2023-08-11\\
                       2023-08-13; 2023-08-21; 2023-09-08}
        & 2018-08-27--2023-09-08
        & 5 years
        & 928.6
        & 181.6 \\

        \bottomrule
    \end{tabular}%
    } \vspace{-1em}
\end{table*} 

%

%% file: sec/3_method.tex
\section{Method}
\label{sec:method}
 \vspace{-0.25em}
\subsection{Preliminaries}
\label{sec:preliminaries}
 \vspace{-0.25em}
We build upon the object-space correction model of SAT-BA~\cite{mari2021generic, satbav2}, following ASP~\cite{beyer2018ames}. A 3D transformation $\mathcal{T}$ is applied before the original RPC projection $\mathcal{P}$. While ASP uses a rotation and translation, SAT-BA adopts the rotation-only correction \vspace{-0.5em}
\begin{equation}
    \mathcal{T}(\mathbf{X})
    = R(\mathbf{X}-\mathbf{C})+\mathbf{C}, \vspace{-0.5em}
\end{equation}
where $\mathbf{C}$ is an approximate camera center. We adopt this parameterization for all local BA optimizations and denote the corrected projection by \vspace{-0.5em}
\begin{equation}
    \mathcal{P}'=\mathcal{P}\circ\mathcal{T}. \vspace{-0.5em}
\end{equation}
A corrected RPC can then be fitted to $\mathcal{P}'$ from sampled 3D--2D correspondences~\cite{rpcfit,satbav2}.

\subsection{Cross-product RPC Pre-alignment}
\label{sec:global_alignment}
 \vspace{-0.25em}
Before applying BA on a local crop grid, we first reduce potential large cross-product misalignments caused by inaccurate initial RPCs and challenging viewing geometries. Without this step, crops selected from corresponding geographic regions may share insufficient image content for reliable local matching. We therefore estimate a global 2D shift-and-scale transformation for each product relative to a reference image, with the objective of increasing the overlap between corresponding crop regions.

\pparagraph{Product-level image correspondences.}
Given $N$ image products $\{\mathcal{I}_i\}_{i=1}^{N}$, we denote the RPC projection and localization functions associated with product $\mathcal{I}_i$ by \vspace{-0.5em}
\begin{equation}
    \mathcal{P}_i:\mathbb{R}^3\rightarrow\mathbb{R}^2,
    \qquad
    \mathcal{L}_i:\mathbb{R}^2\times\mathbb{R}\rightarrow\mathbb{R}^3, \vspace{-0.5em}
\end{equation}
respectively. The projection $\mathcal{P}_i$ maps an object-space point
$\mathbf{X}=(\lambda,\phi,h)^\top$ to image coordinates
$\mathbf{x}=(c,r)^\top$, whereas $\mathcal{L}_i$ maps an image coordinate and
an altitude hypothesis $h$ back to object space.

Let $\Omega_i$ denote the geographic footprint of product $\mathcal{I}_i$, obtained from its original RPC. We select as reference the product with the largest accumulated geographic overlap with the remaining products, \vspace{-0.75em}
\begin{equation}
    \mathcal{I}_\star =
    \mathcal{I}_{\arg\max_i S_i},
    \qquad
    S_i =
    \sum_{j\neq i}
    \frac{
        |\Omega_i \cap \Omega_j|
    }{
        |\Omega_i \cup \Omega_j|
    }. \vspace{-0.75em}
    \label{eq:reference_product}
\end{equation}
Thus, $S_i$ measures the accumulated pairwise intersection-over-union of product $\mathcal{I}_i$ with the rest of the collection. 

For each remaining product $\mathcal{I}_i$, we extract SIFT correspondences~\cite{lowe2004distinctive} with respect to the reference product $\mathcal{I}_\star$. Since this stage only requires a coarse global alignment, both products are resized to 2048 pixels along their largest dimension while preserving their aspect ratio. At this resolution, SIFT provides sufficiently reliable correspondences at low computational cost, making more expensive learned matchers unnecessary for this pre-alignment stage. The resulting matches are mapped back to the original image resolution, yielding the correspondence set \vspace{-0.15em}
\begin{equation}
    \mathcal{M}_{\star i}
    =
    \left\{
        \left(\mathbf{x}_\star^k,\mathbf{x}_i^k\right)
    \right\}_{k=1}^{K_i}, \vspace{-0.15em}
    \label{eq:product_correspondences}
\end{equation}
where $\mathbf{x}_\star^k$ and $\mathbf{x}_i^k$ denote corresponding full-resolution image coordinates in the reference and query products, and $K_i$ is the number of retained correspondences for product $\mathcal{I}_i$.

\pparagraph{Shift-and-scale estimation.}
For each query product $\mathcal{I}_i$, we estimate a global 2D shift-and-scale
transformation from the SIFT correspondences $\mathcal{M}_{\star i}$. The
objective is to compensate for large initial RPC misalignments such that
corresponding image points localize to nearby 3D positions when evaluated at
the same altitude. Specifically, we define
$\mathcal{A}_i:\mathbb{R}^2\rightarrow\mathbb{R}^2$ as \vspace{-0.5em}
\begin{equation}
    \mathcal{A}_i(\mathbf{x}_i)
    =
    \begin{bmatrix}
        s_i^c c_i + t_i^c \\
        s_i^r r_i + t_i^r \vspace{-0.5em}
    \end{bmatrix},
    \label{eq:shift_scale_transform}
\end{equation}
where $s_i^c$ and $s_i^r$ denote the column and row scale factors, and
$t_i^c$ and $t_i^r$ the corresponding shifts. A single transformation is
estimated for each product and applied globally across its image domain.
Since $\mathcal{I}_\star$ defines the common alignment frame, we fix
$\mathcal{A}_\star$ to the identity, i.e., \vspace{-0.25em}
\begin{equation}
    s_\star^c=s_\star^r=1,
    \qquad
    t_\star^c=t_\star^r=0. \vspace{-0.25em}
\end{equation}

For each match
$(\mathbf{x}_\star^k,\mathbf{x}_i^k)\in\mathcal{M}_{\star i}$, we evaluate
both observations at a common approximate terrain height $h_k$. Since only
an approximate height is required at this stage, $h_k$ is obtained from the
Copernicus GLO-30 digital elevation model. The transformation parameters
$\boldsymbol{\theta}_i=(s_i^c,s_i^r,t_i^c,t_i^r)$ are estimated by minimizing
the 3D discrepancy between corresponding localized points: \vspace{-0.5em}
\begin{equation}
    \hat{\boldsymbol{\theta}}_i
    =
    \arg\min_{\boldsymbol{\theta}_i}
    \sum_{k=1}^{K_i}
    \rho_\beta\!\left(
        d_{\mathrm{ECEF}}\!\left(
            \mathcal{L}_\star(\mathbf{x}_\star^k,h_k),
            \mathcal{L}_i\!\left(
                \mathcal{A}_i(\mathbf{x}_i^k),h_k
            \right)
        \right)
    \right), \vspace{-0.05em}
    \label{eq:shift_scale_optimization}
\end{equation}
where $d_{\mathrm{ECEF}}$ denotes Euclidean distance in meters after conversion
to Earth-centered, Earth-fixed coordinates. We use a Smooth-$L_1$ robust loss
$\rho_\beta$ with transition parameter $\beta=5\,\mathrm{m}$.
The estimated transformation defines the pre-aligned RPC functions as \vspace{-0.05em}
\begin{equation}
\widetilde{\mathcal{L}}_i(\mathbf{x},h)
= \mathcal{L}_i(\mathcal{A}_i(\mathbf{x}),h),
\qquad
\widetilde{\mathcal{P}}_i(\mathbf{X})
= \mathcal{A}_i^{-1}(\mathcal{P}_i(\mathbf{X})).
\label{eq:prealigned_rpc}
\end{equation}
These pre-aligned RPCs are used to define the crop regions for local BA.

\subsection{Local crop-mode bundle adjustment}
\label{sec:crop_ba}
\vspace{-0.45em}
After cross-product pre-alignment, we independently perform BA on a sparse grid of local regions distributed across the product footprint. The pre-aligned RPCs are used to generate crop groups with corresponding scene content across products.

\pparagraph{Crop-grid construction.}
We define a regular grid of $w\times w$ windows over the reference product $\mathcal{I}_\star$ with stride $d$. For each grid location $g$, we map the window center $\mathbf{x}_\star^g$ to object space at an approximate terrain height $h_g$, and project the resulting point $\mathbf{X}_g$ into each remaining product using the pre-aligned RPCs: \vspace{-0.5em}
\begin{equation}
    \mathbf{X}_g =
    \widetilde{\mathcal{L}}_\star(\mathbf{x}_\star^g,h_g),
    \qquad
    \mathbf{x}_i^g =
    \widetilde{\mathcal{P}}_i(\mathbf{X}_g).
    \label{eq:crop_centers} \vspace{-0.5em}
\end{equation}
A $w\times w$ crop centered at each $\mathbf{x}_i^g$ then defines a crop group covering approximately the same geographic region across products. The stride $d$ controls the spatial density of the grid: $d<w$ yields overlapping crops, $d=w$ contiguous crops, and $d>w$ a sparse grid with unprocessed regions between neighboring crops. We use the latter configuration to reduce the number of regions requiring correspondence extraction and BA.

\pparagraph{Local bundle adjustment.}
We independently apply SAT-BA~\cite{mari2021generic,satbav2} to each crop
group. Operating locally makes correspondence extraction tractable and enables
the use of advanced matchers; detector-based and detector-free alternatives are
evaluated in Sec.~\ref{sec:experiments}. This yields independent local BA solutions that are geometrically consistent within each region but may differ by a spatial gauge. We reconcile them in the
following stage before fitting a single refined RPC per product.


\subsection{Local gauge correction}
\label{sec:gauge_correction}
\vspace{-0.45em}

Although each local BA is geometrically consistent across products,
independently optimized crop groups may lie in different spatial gauges,
particularly along depth. Residual localization errors and differences in
acquisition geometry can further amplify these discrepancies. Consequently,
the local solutions cannot be directly combined to fit a single product-level
RPC. We therefore estimate a shared 3D translation for each crop group to
align the local solutions into a coherent object-space frame.

\pparagraph{Composed local camera model.}
Let $\mathcal{C}_{i,g}$ denote the object-space correction estimated by local
BA for product $\mathcal{I}_i$ in crop group $\mathcal{G}_g$. In our
implementation, $\mathcal{C}_{i,g}$ is a 3D rotation in Earth-centered,
Earth-fixed (ECEF) coordinates about the local crop center. Rather than
fitting an intermediate crop-level RPC, we directly compose this correction
with the original full-product RPC $\mathcal{P}_i$:
\vspace{-0.5em}
\begin{equation}
    \widetilde{\mathcal{P}}_{i,g}
    =
    \mathcal{P}_i \circ \mathcal{C}_{i,g}.
    \label{eq:composed_local_camera}
\end{equation}
This avoids extrapolating a crop-locally fitted RPC beyond its fitting volume
while retaining the original full-product sensor model.

\pparagraph{Crop-level gauge model.}
We model the gauge difference of crop group $\mathcal{G}_g$ as a 3D
translation
\vspace{-0.5em}
\begin{equation}
    \mathcal{T}_g(\mathbf{X})
    =
    \mathbf{X}+\mathbf{t}_g,
    \label{eq:gauge_transform}
\end{equation}
where $\mathbf{t}_g\in\mathbb{R}^3$ is expressed in a local East--North--Up
(ENU) frame. The same translation is shared by all products in the crop
group, preserving the relative geometry recovered by local BA. We evaluate
alternative gauge models in Sec.~\ref{sec:ablations}.

\pparagraph{Gauge correction estimation.}
We jointly estimate the gauge translations by enforcing consistency between
neighboring crop groups. Let $\mathcal{E}$ denote the set of neighboring
crop-group pairs and $\mathcal{V}_{gg'}$ the products shared by
$\mathcal{G}_g$ and $\mathcal{G}_{g'}$. For each
$(g,g')\in\mathcal{E}$, we sample $Q$ points
$\{\mathbf{X}_{gg'}^q\}_{q=1}^{Q}$ in the 3D volume spanning the two crop
regions and their common valid RPC altitude range. These points are used only
to compare the neighboring local camera models.

Since $\mathcal{T}_g$ maps the local crop frame to the common frame, a point
in the common frame is projected through crop group $\mathcal{G}_g$ as
\vspace{-0.5em}
\begin{equation}
\begin{aligned}
    \mathbf{x}_{i,g}^{q}
    &=
    \left(
        \mathcal{P}_i
        \circ
        \mathcal{C}_{i,g}
        \circ
        \mathcal{T}_g^{-1}
    \right)
    \left(\mathbf{X}_{gg'}^q\right)
    \\
    &=
    \mathcal{P}_i\!\left(
        \mathcal{C}_{i,g}\!\left(
            \mathbf{X}_{gg'}^q-\mathbf{t}_g
        \right)
    \right).
\end{aligned}
\label{eq:gauge_projection}
\end{equation}
Thus, gauge estimation directly aligns the original RPCs composed with their
local BA corrections, without relying on crop-level RPC fitting.

Neighbor consistency determines the relative crop translations but leaves a
common translation ambiguity. We resolve it with a weak zero-centered prior:
\vspace{-0.5em}
\begin{equation}
\begin{aligned}
    \{\hat{\mathbf{t}}_g\}
    =
    \arg\min_{\{\mathbf{t}_g\}}
    \quad
    &\sum_{(g,g')\in\mathcal{E}}
    \sum_{i\in\mathcal{V}_{gg'}}
    \sum_{q=1}^{Q}
    \rho\!\left(
        \left\|
            \mathbf{x}_{i,g}^{q}
            -
            \mathbf{x}_{i,g'}^{q}
        \right\|_2
    \right)
    \\
    &+
    \lambda_{\mathrm{prior}}
    \sum_g
    \left\|
        \mathbf{t}_g
    \right\|_2^2 .
\end{aligned}
\label{eq:gauge_optimization}
\end{equation}
Here, $\mathbf{x}_{i,g'}^q$ is defined analogously to
Eq.~\ref{eq:gauge_projection}, and $\rho$ is a robust soft-$L_1$ loss.
The first term aligns neighboring local solutions, while the weak prior
resolves their common translation ambiguity.

\subsection{Product-level RPC fitting}
\label{sec:rpc_fitting}
\vspace{-0.5em}
After gauge correction, the local BA solutions share a coherent object-space frame and can be combined into a product-level camera model. For each product $\mathcal{I}_i$, we sample image locations and altitudes within each crop and use its locally adjusted RPC and gauge correction to generate 3D--2D correspondences. Samples are aggregated across crops and used to fit a single refined RPC $\widehat{\mathcal{P}}_i$ with \textit{rpcfit}~\cite{rpcfit}. This consolidates the local corrections $\{\widehat{\mathcal{P}}_{i,g}\}_g$ into a single product-level RPC without requiring BA over the complete image footprint. 

%% file: sec/4_experiments.tex
\section{Experiments}
\label{sec:experiments}
\vspace{-0.75em}





\begin{figure}[t]
\centering
\includegraphics[
    width=\linewidth,
    trim=0.25cm 0.25cm 0.25cm 0.25cm, 
    clip
]{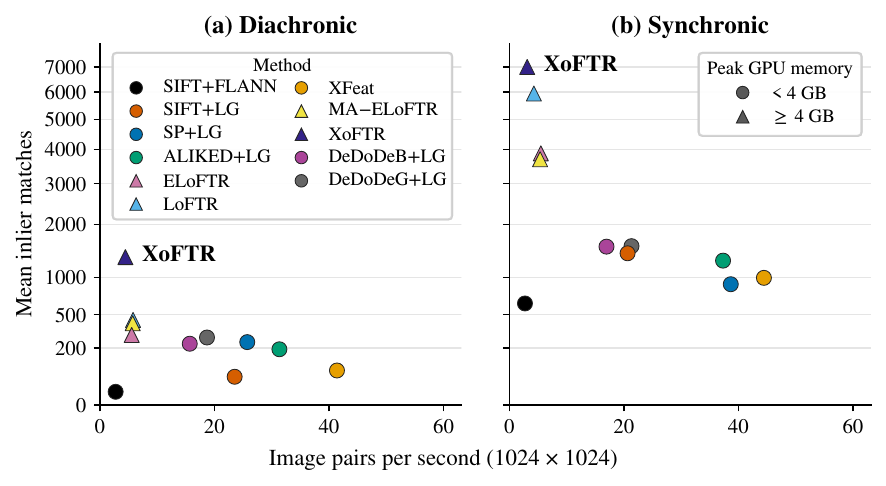}
\caption{
\textbf{Comparison between detector-based and detector-free matching methods.} 
We benchmark the speed and the number of inlier matches for a number of methods, in both synchronic and diachronic scenarios. \vspace{-1.5em}
}
\label{fig:matcher_comparison}
\end{figure}

\begin{figure*}[t]
    \centering
    \begin{subfigure}[t]{0.49\linewidth}
        \centering
        \includegraphics[width=\linewidth]
        {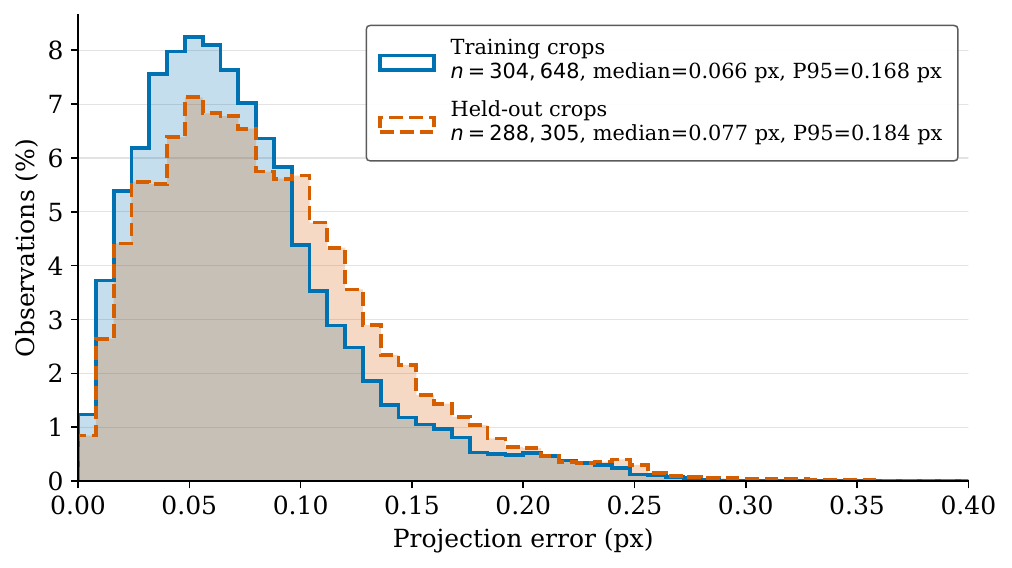}
        \caption{Paris scene (6 products).}
        \label{fig:paris_histogram_left}
    \end{subfigure}
    \hfill
    \begin{subfigure}[t]{0.49\linewidth}
        \centering
        \includegraphics[width=\linewidth]
        {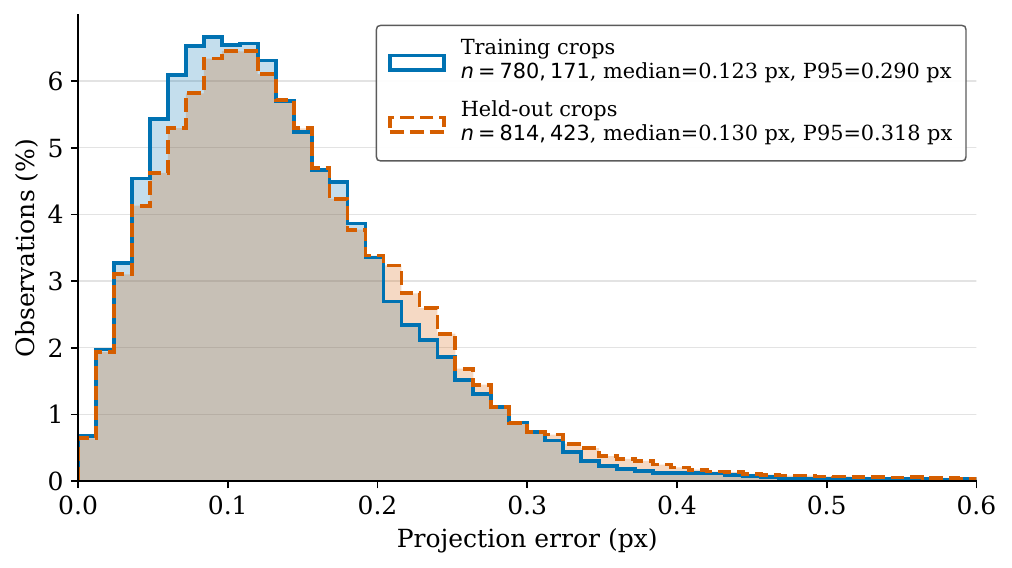}
        \caption{Toulouse scene (12 products).}
        \label{fig:paris_histogram_right}
    \end{subfigure}
    \vspace{-0.5em}
    \caption{
    \textbf{Product-level RPC fitting and generalization accuracy.}
    Pixel projection errors between the fitted product-level RPCs and gauge-aligned
    local BA RPCs for (a) Paris and (b) Toulouse, evaluated on crops used for
    fitting and spatially interleaved held-out crops. Similar error distributions
    show that sparse local BA is sufficient for accurate product-level RPC fitting. \vspace{-0.75em}
    }
    \label{fig:paris_histogram_comparison}
\end{figure*}

\begin{table*}[t]
\centering
\caption{
\textbf{Held-out reprojection error of original and fitted RPCs.}
Following Mari \textit{et al.}~\cite{satbav2}, points triangulated from two
observations are reprojected into a held-out product. Crop-local BA provides
the geometric reference, retaining observations below $2\,\mathrm{px}$.
$N$ is the number of evaluated observations. Errors are in pixels; lower is
better. \vspace{-0.75em}
}
\label{tab:rpc_point_transfer}
\resizebox{0.81\textwidth}{!}{%
\begin{tabular}{llc cc cc cc cc}
\toprule
& & &
\multicolumn{2}{c}{Original RPC} &
\multicolumn{2}{c}{Global BA baseline} &
\multicolumn{2}{c}{Fitted RPC} &
\multicolumn{2}{c}{Crop-local BA (reference)} \\
\cmidrule(lr){4-5}
\cmidrule(lr){6-7}
\cmidrule(lr){8-9}
\cmidrule(lr){10-11}
Scene & Product & ($N$)
& Median $\downarrow$ & P95 $\downarrow$
& Median $\downarrow$ & P95 $\downarrow$
& Median $\downarrow$ & P95 $\downarrow$
& Median & P95 \\
\midrule
Strasbourg
& 20220630-1032418 & 12,313
& 514.29 & 1024.35
& 500.58 & 1359.59
& \textbf{0.69} & \textbf{1.78}
& 0.65 & 1.67 \\
& 20220630-1033156 & 11,868
& 98.00 & 198.21
& 820.31 & 1065.84
& \textbf{0.27} & \textbf{0.64}
& 0.27 & 0.63 \\
& 20220630-1033266 & 13,023
& 84.42 & 181.92
& 811.58 & 1009.50
& \textbf{0.34} & \textbf{0.78}
& 0.33 & 0.76 \\
\cmidrule(lr){2-11}
& \textbf{Overall} & \textbf{37,204}
& 128.38 & 900.72
& 779.09 & 1105.95
& \textbf{0.37} & \textbf{1.38}
& 0.36 & 1.31 \\

\midrule

Paris
& 20220925-1102414 & 11,074
& 83.42 & 160.57
& 95.20 & 219.47
& \textbf{0.33} & \textbf{0.93}
& 0.33 & 0.95 \\
& 20220925-1102500 & 11,185
& 75.34 & 152.21
& 86.49 & 216.55
& \textbf{0.36} & \textbf{0.92}
& 0.33 & 0.90 \\
& 20230503-1111180 & 7,401
& 1046.44 & 2279.81
& 727.07 & 1927.12
& \textbf{0.74} & \textbf{1.93}
& 0.71 & 1.75 \\
& 20230531-1055436 & 11,039
& 110.24 & 217.78
& 112.05 & 320.75
& \textbf{0.52} & \textbf{1.34}
& 0.51 & 1.33 \\
& 20230531-1055516 & 1
& 124.05 & 124.05
& 172.44 & 172.44
& \textbf{0.71} & \textbf{0.71}
& 0.68 & 0.68 \\
& 20230531-1055596 & 4
& 42.29 & 67.83
& 89.70 & 144.57
& \textbf{0.81} & \textbf{1.63}
& 0.70 & 1.64 \\
\cmidrule(lr){2-11}
& \textbf{Overall} & \textbf{40,704}
& 100.66 & 1588.89
& 110.79 & 1252.06
& \textbf{0.43} & \textbf{1.38}
& 0.41 & 1.35 \\

\midrule

Toulouse
& 20180827-1115160 & 5,107
& 910.67 & 3301.09
& 889.69 & 3313.51
& \textbf{0.69} & \textbf{1.81}
& 0.70 & 1.71 \\
& 20190222-1048236 & 7,375
& 704.48 & 2373.35
& 693.78 & 2399.28
& \textbf{0.61} & \textbf{1.69}
& 0.62 & 1.64 \\
& 20190704-1034428 & 2,733
& 1781.18 & 3005.67
& 1751.36 & 3731.18
& \textbf{0.77} & \textbf{1.93}
& 0.73 & 1.72 \\
& 20200807-1056339 & 13,285
& 149.02 & 1459.26
& 151.42 & 1385.81
& \textbf{0.48} & \textbf{1.47}
& 0.49 & 1.40 \\
& 20201017-1100371 & 7,532
& 280.27 & 2283.71
& 350.85 & 2212.77
& \textbf{0.52} & \textbf{1.65}
& 0.52 & 1.47 \\
& 20210329-1056584 & 9,453
& 157.85 & 1097.55
& 191.45 & 1154.68
& \textbf{0.66} & \textbf{1.89}
& 0.67 & 1.72 \\
& 20220710-1057493 & 7,572
& 155.01 & 1224.18
& 143.41 & 1272.70
& \textbf{0.69} & \textbf{1.89}
& 0.67 & 1.72 \\
& 20230811-1054038 & 3
& 224.72 & 281.16
& 317.11 & 326.16
& \textbf{1.47} & \textbf{1.70}
& 1.65 & 1.90 \\
& 20230908-1039151 & 1
& 348.77 & 348.77
& 329.42 & 329.42
& \textbf{0.62} & \textbf{0.62}
& 0.63 & 0.63 \\
\cmidrule(lr){2-11}
& \textbf{Overall} & \textbf{53,061}
& 275.46 & 2499.83
& 312.61 & 2459.87
& \textbf{0.59} & \textbf{1.76}
& 0.60 & 1.63 \\
\bottomrule
\end{tabular}%
} \vspace{-1em}
\end{table*}

\begin{figure*}[t]
    \centering
    \setlength{\tabcolsep}{1.0pt}
    \renewcommand{\arraystretch}{1.2}

    \begin{tabular}{c@{\hspace{1.5mm}}ccccc}
        & \scriptsize 2018-08-27
        & \scriptsize 2020-08-07
        & \scriptsize 2022-07-10
        & \scriptsize 2023-08-13
        & \scriptsize 2023-09-08 \\

        \adjustbox{valign=c}{%
            \rotatebox[origin=c]{90}{\scriptsize Without pre-alignment}}
        & \includegraphics[width=0.187\textwidth,valign=c]{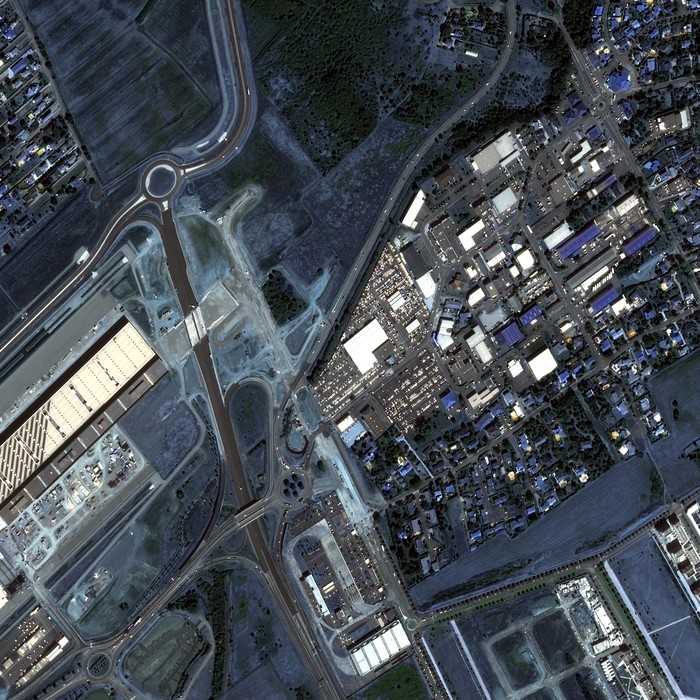}
        & \includegraphics[width=0.187\textwidth,valign=c]{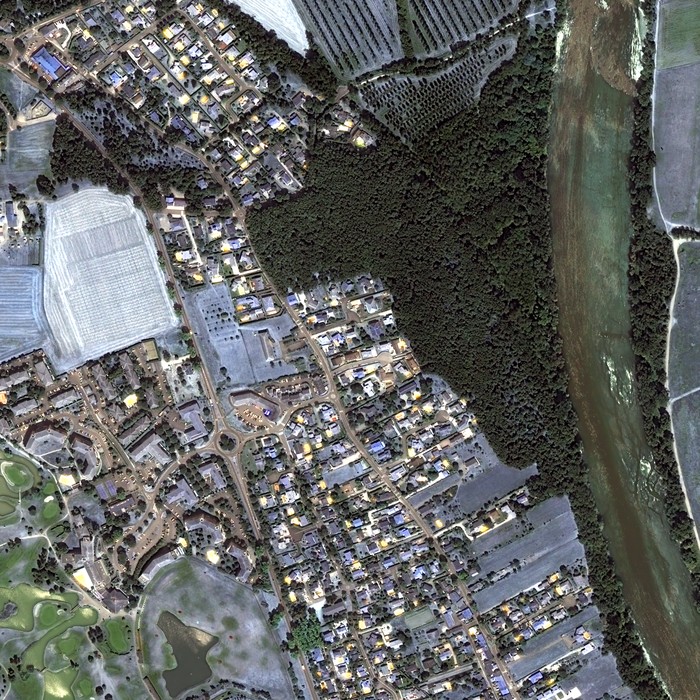}
        & \includegraphics[width=0.187\textwidth,valign=c]{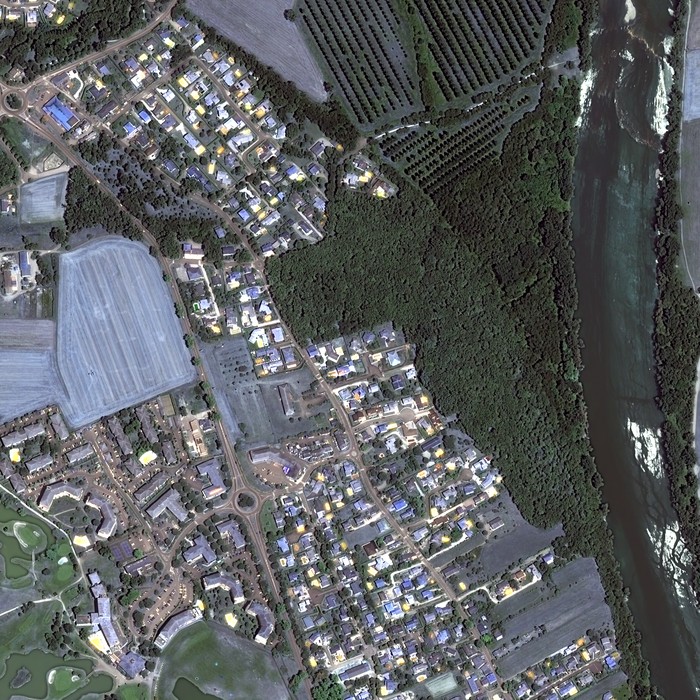}
        & \includegraphics[width=0.187\textwidth,valign=c]{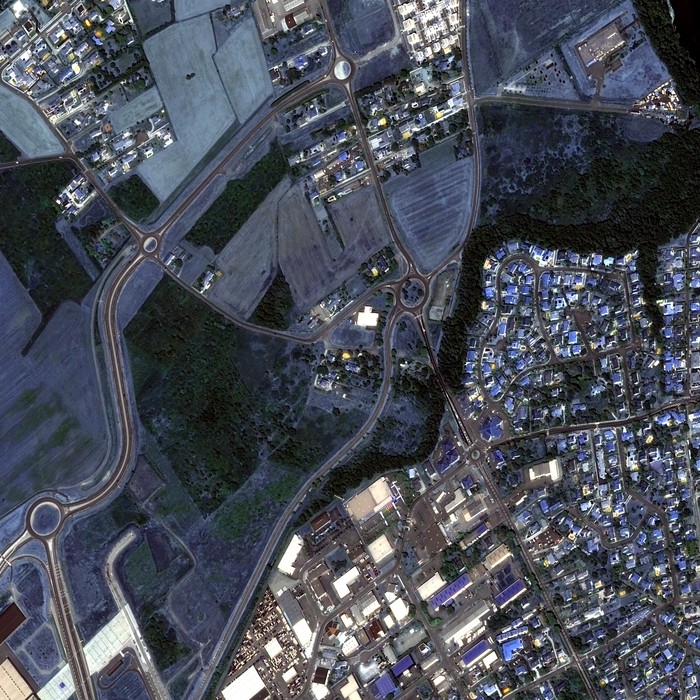}
        & \includegraphics[width=0.187\textwidth,valign=c]{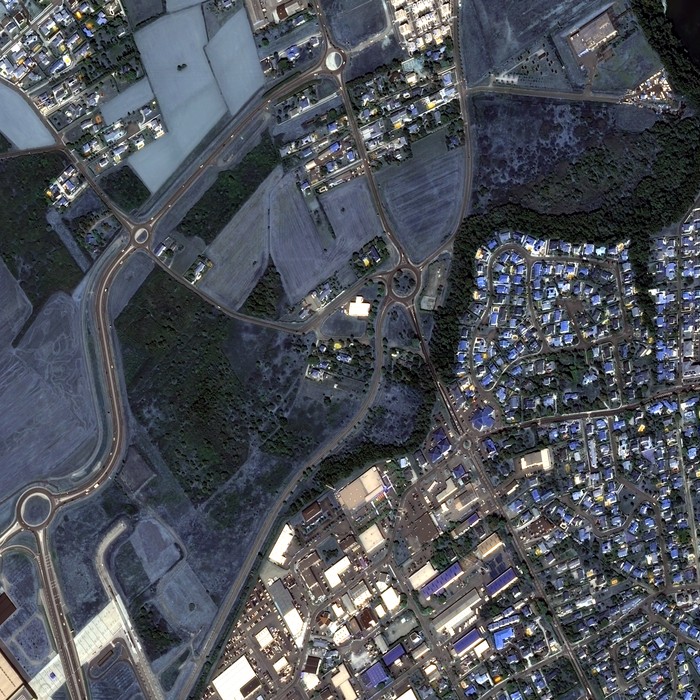} \\
        \noalign{\vskip 0.75mm}

        \adjustbox{valign=c}{%
            \rotatebox[origin=c]{90}{\scriptsize With pre-alignment}}
        & \includegraphics[width=0.187\textwidth,valign=c]{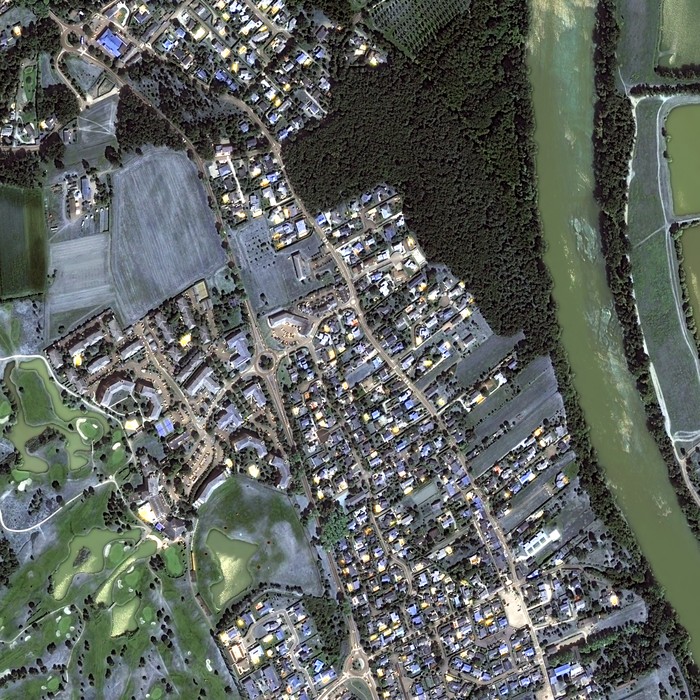}
        & \includegraphics[width=0.187\textwidth,valign=c]{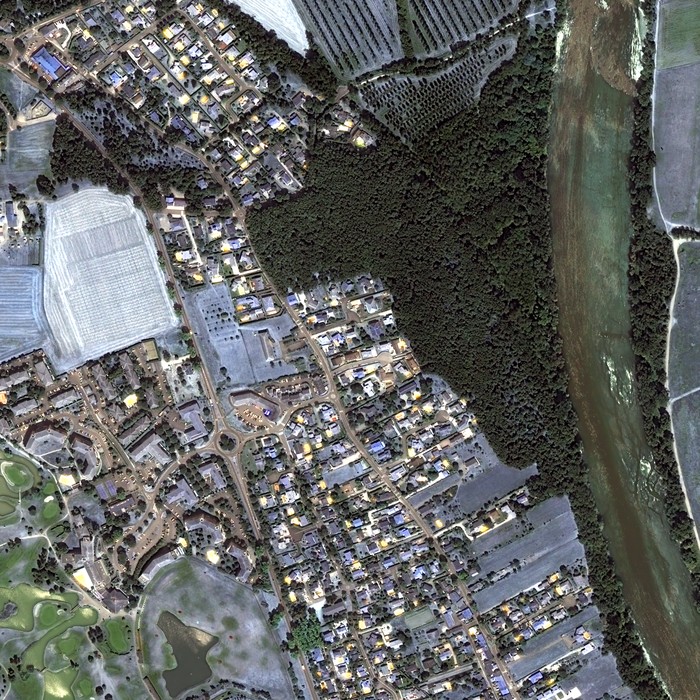}
        & \includegraphics[width=0.187\textwidth,valign=c]{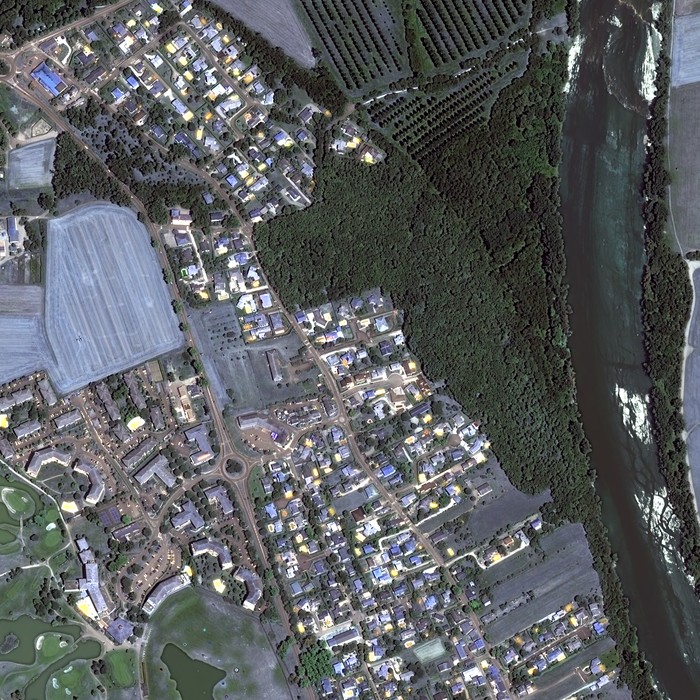}
        & \includegraphics[width=0.187\textwidth,valign=c]{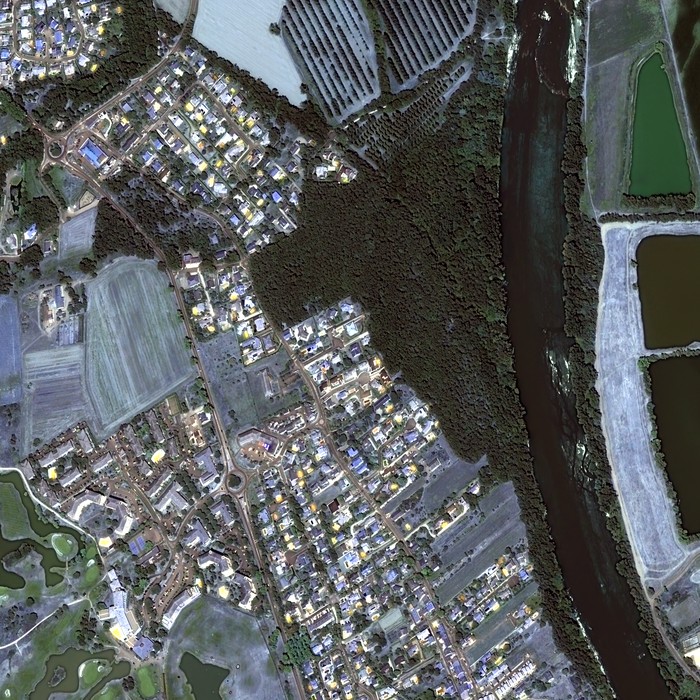}
        & \includegraphics[width=0.187\textwidth,valign=c]{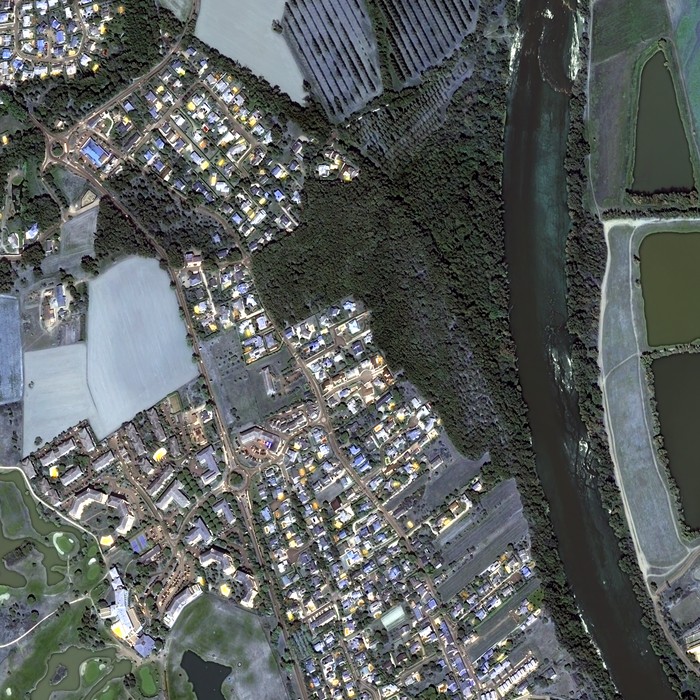}
    \end{tabular}
    \caption{
    \textbf{Effect of cross-product pre-alignment for the Toulouse scene.}
    Each column shows corresponding crops extracted across different products. With pre-alignment, the crops cover the same geographic region, providing sufficient visual overlap for reliable keypoint matching and local BA. Without pre-alignment, RPC localization errors shift the crops toward different geographic regions, substantially reducing their visual overlap and preventing reliable cross-product matching. \vspace{-1.5em}
}
    
    \label{fig:toulouse_alignment_comparison}
\end{figure*}
\pparagraph{Metrics.}
RPC bundle adjustment is commonly evaluated from GCP reprojection errors~\cite{grodecki2003block,fraser2005bias}. When GCPs are unavailable, geometric consistency can instead be measured from observations excluded from the adjustment~\cite{ban2024rational,ling2020matching}. We use this \emph{held-out reprojection error}, triangulating multi-view correspondences from two or more observations and measuring their reprojection error in a held-out view~\cite{brovelli2008accuracy,irschara2010towards,satbav2}. We additionally report the \emph{common-3D-point projection error} between the fitted product-level RPC and gauge-aligned crop-local RPC when projecting the same sampled 3D points. For both metrics, we report median and 95th-percentile errors in pixels.

\pparagraph{Data.}
For the feature-matching benchmark, we use WorldView-3 imagery from DFC2019 ~\cite{bosch2019semantic,lesaux20192019}, enabling comparison with previous work~\cite{satbav2} under synchronic and diachronic conditions. We report the mean number of geometrically verified inliers and matching throughput. For product-level evaluation, we use three multi-view Pléiades sequences over Paris (6 products), Strasbourg (3), and Toulouse (12), summarized in Table~\ref{tab:evaluation_scenes}.

\pparagraph{Implementation details.}
We evaluate \(1024^2\) and \(2048^2\)-pixel crops with strides of \(1024\), \(2048\), \(4096\), and \(8192\) pixels. Pre-alignment uses SIFT ~\cite{lowe2004distinctive} at a maximum image dimension of \(2048\) pixels, followed by homography-based RANSAC, with elevations from Copernicus GLO-30~\cite{copernicus_dem}. Shift-and-scale estimation uses a Smooth-\(L_1\) loss with a \(5\,\mathrm{m}\) transition threshold. Local BA follows SAT-BA, using XoFTR in our main configuration. Gauge correction uses 300 3D samples per neighboring crop pair and a soft-\(L_1\) projection loss. Product-level RPCs are fitted with \textit{rpcfit}~\cite{rpcfit} using a \(5\times5\) grid at five altitude levels per crop. XoFTR runs on one NVIDIA GB200 GPU; gauge correction and RPC fitting run on CPU.

\pparagraph{Spatial gauge ambiguity under partial footprint overlap.}
Gauge alignment becomes ill-posed when crop groups contain different product subsets, as their local BAs may recover incompatible spatial gauges. A shared crop transformation may then be insufficient, while product-specific transformations would break the cross-product consistency established by BA. We therefore fit and evaluate product-level RPCs within the common product footprint, where all local BAs contain the same products. For completeness, we report results over the full product footprints in the supplementary. Performance remains comparable overall, although errors increase in regions with varying product overlap, i.e. for Toulouse, where the composition of products changes more frequently across crop groups. Extending the gauge formulation to explicitly handle varying product subsets is left for future work.
\vspace{-0.25em}

\subsection{Comparison of Feature Matchers}
\label{sec:matcher_comparison}
 \vspace{-0.5em}
Local BA enables the use of advanced matchers that would be costly at full product resolution. We extend the detector-based benchmark of Mari et al.~\cite{satbav2} to detector-free methods, evaluating 155 synchronic and 155 diachronic \(1024\times1024\) WorldView-3 crop pairs from DFC2019 ~\cite{bosch2019semantic,lesaux20192019}. Fig.~\ref{fig:matcher_comparison} compares matching runtime and geometrically verified inliers, with detailed results provided in the supplementary material. XoFTR consistently produces more inliers than detector-based alternatives under both acquisition settings, and is therefore used in our RPC refinement pipeline.

\subsection{Product-Level RPC Refinement Results} 
\label{sec:main_results}  
 \vspace{-0.5em}
In this section, we evaluate the refined RPCs against their local crop BA correspondences via the 
earlier introduced held-out reprojection error and 3D-point projection error.

\pparagraph{Global RPC fitting vs. local BA.}
We perform local BA on a dense, non-overlapping grid of $2048\times2048$-pixel crops with a stride of $2048$ pixels, and estimate one gauge correction per crop as described in Sec.~\ref{sec:gauge_correction}. We then partition the crops using the checkerboard split shown in Fig.~\ref{fig:general_diagram}. One subset is used to fit the product-level RPCs, while the other is held out for evaluation. Fig.~\ref{fig:paris_histogram_comparison} reports the 3D-point projection error relative to the gauge-aligned local BA RPCs for both the fitting and evaluation regions of the Paris and Toulouse scenes. Both subsets exhibit similar sub-pixel error distributions, showing that a single product-level RPC can represent multiple independent local BA solutions and generalize to regions not used during fitting. This supports performing local BA on a sparse crop grid, avoiding dense refinement over the complete image footprint.


\pparagraph{Held-out reprojection results.}
Table~\ref{tab:rpc_point_transfer} evaluates the cross-product held-out reprojection error of the refined product-level RPCs. For each feature track used during local crop BA, we triangulate a 3D point from two products and reproject it into a third, held-out product. The reprojection error is measured against the corresponding keypoint observation in the held-out product. To discard unreliable feature tracks, we retain only those with a held-out reprojection error below 2 pixels when evaluated using the locally adjusted crop RPCs. We additionally report a global BA baseline that jointly optimizes all feature tracks collected from the local crop regions using the same BA formulation. This direct global optimization is unstable and yields substantially larger errors, showing that simply aggregating the local correspondences into a single BA problem does not provide a reliable product-level solution. In contrast, the fitted product-level RPCs substantially reduce the error compared to the original RPCs, achieving median errors of $0.34$, $0.44$, and $0.61$ pixels on Strasbourg, Paris, and Toulouse, respectively. Their performance approaches that of the local crop BA solutions, demonstrating that the fitted RPCs preserve the cross-product geometric consistency achieved by local BA.

\subsection{Ablation Studies}
\label{sec:ablations}
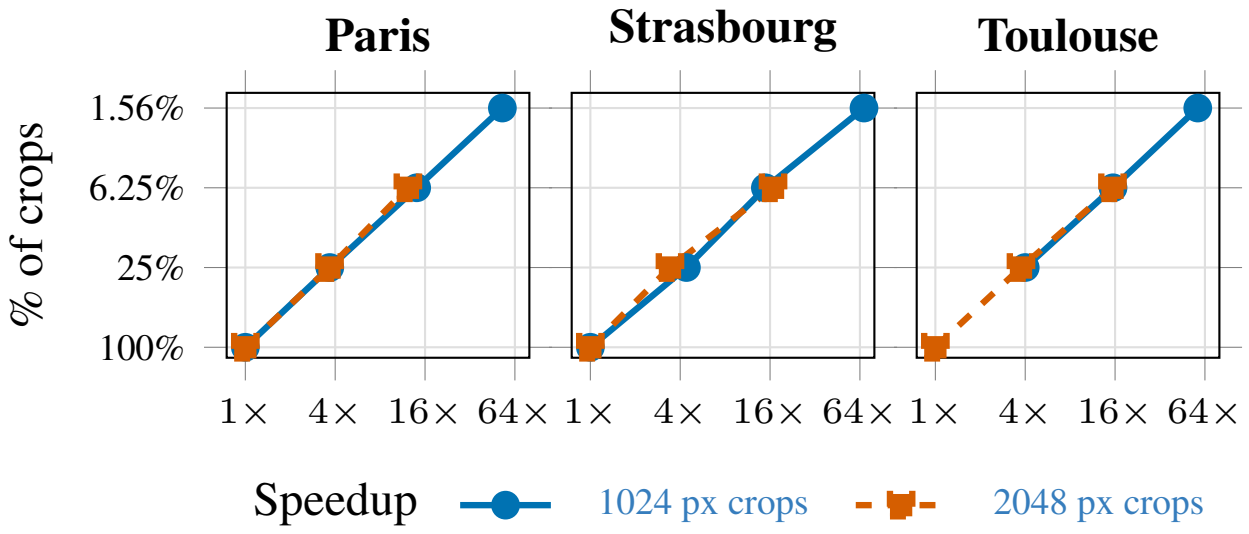
\begin{figure}[t]
    \centering
    \input{figures/crop_ba_grid_speedup_pgfplots.tex}
    \caption{
    \textbf{Runtime speedup of sparse processing relative to dense crop processing.}
        Processing \(40\%\) of the dense grid yields an approximately \(2.5\times\) speedup, and 25\% leads to \(4\times\) speedup. \vspace{-1em}
    }
    \label{fig:crop_ba_speedup}
\end{figure}

 \vspace{-0.75em}
\pparagraph{Efficiency--accuracy trade-off.}
We evaluate how reducing the number of processed crops affects product-level
RPC accuracy. On Paris, we use a dense grid of \(2048\times2048\)-pixel crops
with stride \(2048\) as reference and randomly select increasing fractions of
the 88 crops within the common product intersection. Table~\ref{tab:training_crop_ablation}
reports held-out point-transfer errors over five random seeds. Very sparse
selections are unstable, while accuracy remains stable from approximately
\(40\%\) of the crops. Figure~\ref{fig:crop_ba_speedup} shows the corresponding
computational gain when increasing the crop stride: processing approximately
\(40\%\) of the dense grid provides a \(2.5\times\) speedup while maintaining
comparable geometric accuracy.

\begin{table}[t]
    \centering
    \caption{
    \textbf{Influence of the number of RPC-fitting crops on Paris.}
    Mean $\pm$ standard deviation over five random subsets of the 88 available
    local BA regions. Errors are in pixels; lower is better. \vspace{-0.2em}
    }
    \label{tab:training_crop_ablation}
    \resizebox{0.95\columnwidth}{!}{%
    \begin{tabular}{c cc cc}
    \toprule
    & \multicolumn{2}{c}{Crops} & \multicolumn{2}{c}{Held-out reprojection error} \\
    \cmidrule(lr){2-3}\cmidrule(lr){4-5}
    Target (\%) & Train & Test & Median $\downarrow$ & P95 $\downarrow$ \\
    \midrule
      5 &  6 & 118 & $0.79\!\pm\!0.43$ & $284.56\!\pm\!628.64$ \\
     10 & 12 & 112 & $0.50\!\pm\!0.02$ & $1.67\!\pm\!0.13$ \\
     25 & 31 & 93 & $0.44\!\pm\!0.01$ & $1.41\!\pm\!0.02$ \\
     30 & 37 & 87 & $0.44\!\pm\!0.01$ & $1.41\!\pm\!0.04$ \\
     40 & 50 & 74 & $0.43\!\pm\!0.00$ & $1.39\!\pm\!0.01$ \\
     50 & 62 & 62 & $0.43\!\pm\!0.00$ & $1.38\!\pm\!0.00$ \\
     75 & 93 & 31 & $0.43\!\pm\!0.00$ & $1.38\!\pm\!0.00$ \\
    100 & 124 &  0 & 0.43 & 1.37 \\
    \bottomrule
    \end{tabular}%
    } \vspace{-0.75em}
\end{table}

\pparagraph{Gauge correction analysis.}
We compare gauge models of increasing complexity, including a \textit{None}
baseline that fits RPCs directly from the uncorrected local BA solutions.
Table~\ref{tab:gauge_model_ablation} shows that models without a full 3D
translation produce large tail errors, particularly on Toulouse, where P95
ranges from \(44.17\) to \(79.22\) pixels. A 3D translation reduces P95 to
\(1.46\) pixels on Paris and \(2.22\) pixels on Toulouse, indicating that both
horizontal and vertical gauge offsets must be corrected. Adding tilt or full
rotation provides only marginal improvements, so we adopt the minimally
parameterized 3D translation. Sensitivity to the number of gauge samples is
reported in the supplementary material.

\begin{table}[t]
    \centering
    \small
    \caption{
    \textbf{Held-out reprojection error for different gauge models.}
    All models use the same 50\% checkerboard split. ``Shift 2D'' estimates
    East--North translation and ``Shift 3D'' additionally includes the vertical
    component. ``None'' applies no correction. Errors are in pixels; lower is better. \vspace{-0.25em}
    }
    \label{tab:gauge_model_ablation}
    \resizebox{\columnwidth}{!}{%
    \begin{tabular}{llc cc}
    \toprule
    & & & \multicolumn{2}{c}{Held-out error} \\
    \cmidrule(lr){4-5}
    Scene & Gauge model & Params. & Median $\downarrow$ & P95 $\downarrow$ \\
    \midrule
    Paris & None & 0 & 1.08 & 15.83 \\
     & Shift 2D & 2 & 0.86 & 8.98 \\
     & Rotation & 3 & 1.07 & 13.29 \\
     & Height + rotation & 4 & 0.77 & 3.01 \\
     & Shift 2D + rotation & 5 & 0.89 & 4.66 \\
     & Shift 3D & 3 & 0.43 & 1.38 \\
     & Shift 3D + tilt & 5 & 0.43 & 1.38 \\
     & Shift 3D + rotation & 6 & 0.43 & 1.38 \\
    \midrule
    Toulouse & None & 0 & 1.41 & 20.00 \\
     & Shift 2D & 2 & 1.24 & 51.48 \\
     & Rotation & 3 & 1.52 & 44.77 \\
     & Height + rotation & 4 & 62.01 & 191.36 \\
     & Shift 2D + rotation & 5 & 1.27 & 51.00 \\
     & Shift 3D & 3 & 0.59 & 1.76 \\
     & Shift 3D + tilt & 5 & 0.59 & 1.76 \\
     & Shift 3D + rotation & 6 & 0.59 & 1.77 \\
    \bottomrule
    \end{tabular}%
    
    } \vspace{-0.75em}
\end{table}

\pparagraph{Effect of product pre-alignment.}
Product pre-alignment ensures that corresponding crops from different acquisitions cover the same geographic region, which is essential for reliable local BA. Although this stage may be unnecessary when the original RPCs are sufficiently accurate, large localization errors can otherwise produce crops with little or no visual overlap. Figure~\ref{fig:toulouse_alignment_comparison} illustrates this effect on Toulouse. Without pre-alignment, the extracted crops depict different regions, preventing reliable correspondence estimation, as no keypoints can be extracted across the crops. After pre-alignment, they cover the same area and provide sufficient overlap for successful feature matching and local BA.

\pparagraph{RPC fitting analysis.}
Table~\ref{tab:rpc_fitting_grid_ablation} evaluates RPC fitting with different
sampling densities on Paris and Toulouse. Grids from \(3\times3\times3\) to
\(10\times10\times10\) yield consistently accurate results, while denser
sampling provides no benefit and can increase tail errors. We therefore use a
\(5\times5\times5\) grid as an accurate and computationally efficient
configuration.

\begin{table}[t]
    \centering
    \small
    \caption{
    \textbf{Sensitivity to the RPC fitting grid.}
    Held-out reprojection error for different image and altitude sampling densities.
    Errors are in pixels; lower is better. \vspace{-0.5em}
    }
    \label{tab:rpc_fitting_grid_ablation}
    \setlength{\tabcolsep}{4.5pt}



    \begin{tabular}{llcc}
    \toprule
    Scene & Fitting grid & Median $\downarrow$ & P95 $\downarrow$ \\
    \midrule
    \multirow{5}{*}{Paris} & $3\!\times\!3\!\times\!3$ & 0.43 & 1.39 \\
     & $5\!\times\!5\!\times\!5$ & 0.43 & 1.38 \\
     & $10\!\times\!10\!\times\!10$ & 0.43 & 1.38 \\
     & $20\!\times\!20\!\times\!20$ & 0.43 & 1.41 \\
     & $50\!\times\!50\!\times\!50$ & 0.44 & 1.53 \\
    \midrule
    \multirow{5}{*}{Toulouse} & $3\!\times\!3\!\times\!3$ & 0.60 & 1.84 \\
     & $5\!\times\!5\!\times\!5$ & 0.59 & 1.76 \\
     & $10\!\times\!10\!\times\!10$ & 0.60 & 1.77 \\
     & $20\!\times\!20\!\times\!20$ & 0.60 & 1.79 \\
     & $50\!\times\!50\!\times\!50$ & 0.62 & 1.95 \\
    \bottomrule
    \end{tabular}\vspace{-1em}
\end{table}\vspace{-0.5em}

%% file: figures/crop_ba_grid_speedup_pgfplots.tex

\definecolor{speedCropSmall}{HTML}{0072B2}
\definecolor{speedCropLarge}{HTML}{D55E00}

\begin{tikzpicture}
\begin{groupplot}[
    group style={
        group size=3 by 1,
        horizontal sep=0.28cm,
        y descriptions at=edge left,
    },
    width=0.43\linewidth,
    height=0.40\linewidth,
    xmode=log,
    log basis x=2,
    ymode=log,
    log basis y=2,
    y dir=reverse,
    xmin=0.75,
    xmax=80,
    ymin=1.2,
    ymax=120,
    xtick={1,4,16,64},
    xticklabels={$1\times$,$4\times$,$16\times$,$64\times$},
    ytick={1.5625,6.25,25,100},
    yticklabels={1.56\%,6.25\%,25\%,100\%},
    ylabel={\% of crops},
    title style={font=\small\bfseries, yshift=-0.6mm},
    tick label style={font=\scriptsize},
    label style={font=\small},
    grid=major,
    grid style={draw=gray!25},
    tick align=outside,
]

\nextgroupplot[
    title={Paris},
    legend to name={cropSpeedupLegend},
    legend columns=2,
    legend style={
        draw=none,
        font=\scriptsize,
        column sep=0.22cm,
    },
]
\addplot[
    speedCropSmall, very thick, solid, mark=*, mark size=2.1pt
] coordinates {(1,100) (3.680,25) (14.067,6.25) (52.750,1.5625)};
\addlegendentry{1024 px crops}

\addplot[
    speedCropLarge, very thick, dashed, mark=square*, mark size=2.1pt
] coordinates {(1,100) (3.666,25) (12.276,6.25)};
\addlegendentry{2048 px crops}

\nextgroupplot[title={Strasbourg}]
\addplot[
    speedCropSmall, very thick, solid, mark=*, mark size=2.1pt
] coordinates {(1,100) (4.403,25) (14.881,6.25) (68.170,1.5625)};

\addplot[
    speedCropLarge, very thick, dashed, mark=square*, mark size=2.1pt
] coordinates {(1,100) (3.416,25) (16.750,6.25)};

\nextgroupplot[title={Toulouse}]
\addplot[
    speedCropSmall, very thick, solid, mark=*, mark size=2.1pt
] coordinates {(4,25) (15.504,6.25) (57.308,1.5625)};

\addplot[
    speedCropLarge, very thick, dashed, mark=square*, mark size=2.1pt
] coordinates {(1,100) (3.748,25) (15.367,6.25)};

\end{groupplot}

\node[anchor=north west, font=\small]
    at ([xshift=0.5mm,yshift=-7mm]group c1r1.south west) {Speedup};

\node[anchor=north east]
    at ([xshift=2mm,yshift=-6mm]group c3r1.south east)
    {\ref{cropSpeedupLegend}};
\end{tikzpicture}\vspace{-8.5mm}

%% file: sec/5_conclusion.tex
\section{Conclusion}
\label{sec:conclusion}
\vspace{-0.5em}
We introduced an end-to-end framework for product-level RPC refinement from sparse local bundle adjustments. Our method combines cross-product pre-alignment, local BA, gauge correction, and RPC fitting to recover a single refined RPC per product without exhaustive correspondence extraction. Experiments on multi-view Pléiades imagery show that the fitted RPCs closely reproduce the local BA geometry, achieve sub-pixel median cross-product reprojection errors, and generalize to regions excluded from fitting. Processing approximately \(40\%\) of the dense crop grid preserves geometric accuracy while providing an approximately \(2.5\times\) runtime speedup. Overall, our results demonstrate that accurate product-level RPC refinement does not require dense crop-wise processing.

\section{Acknowledgements}
The project was provided with computing HPC and storage resources by GENCI at CINES, thanks to grant AD011016256R1 on the supercomputer Adastra's MI250x partition and at IDRIS, thanks to grants R1001016831R1 and 2023-AD011011801R3.
Centre Borelli is also with Universit\'{e} Paris Cit\'{e}, SSA and INSERM. 

%% file: sec/supp_mat.tex
\setcounter{page}{1}
\appendix

\section{Additional Experimental Results}
\label{sec:supp_experiments}

This supplementary material provides additional quantitative results supporting
the experimental analysis in the main paper. We first report the complete
feature-matching benchmark used to select XoFTR for local BA, followed by
crop-wise BA runtimes for the evaluated crop configurations. Finally, we
analyze the sensitivity of gauge correction to the number of sampled 3D
points.

\subsection{Detailed Feature-Matching Benchmark}
\label{sec:supp_matchers}

Table~\ref{tab:matcher_comparison} complements the matcher comparison in the
main paper with the complete quantitative results. We report the mean number
of geometrically verified inliers, runtime per image pair, and matching
throughput for detector-based and detector-free methods under synchronic and
diachronic acquisition conditions.

Detector-based methods are considerably faster, with the fastest configurations
processing more than $40$ pairs/s. However, detector-free methods generally
produce substantially more correspondences, particularly under challenging
diachronic conditions. XoFTR obtains the largest number of inliers in both
settings, with $1340.6$ inliers per diachronic pair and $8571.5$ per synchronic
pair. Although its throughput is lower than that of detector-based alternatives,
local crop processing makes this additional matching cost practical. We
therefore use XoFTR for the local BA experiments in the main paper.

\begin{table*}[t]
\centering
\caption{
\textbf{Quantitative comparison of feature-matching methods.}
Detector-based and detector-free methods are evaluated under diachronic and
synchronic conditions. We report geometrically verified inliers, runtime per
pair, and throughput. Best results are shown in bold.
}
\label{tab:matcher_comparison}
\resizebox{0.8\textwidth}{!}{%
\renewcommand{\arraystretch}{1.15}
\begin{tabular}{lclrrrr}
\toprule
\textbf{Setting} & \textbf{Type} & \textbf{Method} &
\textbf{Pairs} & \textbf{Inliers} $\uparrow$ &
\textbf{Runtime (s)} $\downarrow$ & \textbf{Pairs/s} $\uparrow$ \\
\midrule
Diachronic & \multirow{7}{*}{\rotatebox[origin=c]{90}{Detector-based}}
& xfeat & 310 & 73.4 & \textbf{0.024} & \textbf{41.399} \\
 & & aliked\_lightglue & 155 & 191.0 & 0.032 & 31.349 \\
 & & superpoint\_lightglue & 155 & 243.0 & 0.039 & 25.735 \\
 & & sift\_lightglue & 155 & 49.2 & 0.042 & 23.537 \\
 & & dedode\_g & 155 & 279.9 & 0.053 & 18.710 \\
 & & dedode\_b & 155 & 230.7 & 0.064 & 15.698 \\
 & & sift\_flann & 155 & 10.9 & 0.362 & 2.759 \\
\cmidrule(lr){2-7}
 & \multirow{4}{*}{\rotatebox[origin=c]{90}{Detector-free}}
 & LoFTR & 155 & 445.1 & 0.172 & 5.801 \\
 & & MatchAnything-EfficientLoFTR & 155 & 410.0 & 0.174 & 5.738 \\
 & & EfficientLoFTR & 155 & 301.2 & 0.180 & 5.561 \\
 & & XoFTR & 155 & \textbf{1340.6} & 0.224 & 4.461 \\
\midrule
Synchronic & \multirow{7}{*}{\rotatebox[origin=c]{90}{Detector-based}}
& xfeat & 310 & 991.6 & \textbf{0.022} & \textbf{44.451} \\
 & & superpoint\_lightglue & 154 & 894.7 & 0.026 & 38.665 \\
 & & aliked\_lightglue & 155 & 1278.0 & 0.027 & 37.320 \\
 & & dedode\_g & 155 & 1546.9 & 0.047 & 21.336 \\
 & & sift\_lightglue & 155 & 1411.1 & 0.048 & 20.650 \\
 & & dedode\_b & 153 & 1537.1 & 0.059 & 16.969 \\
 & & sift\_flann & 155 & 632.7 & 0.366 & 2.735 \\
\cmidrule(lr){2-7}
 & \multirow{4}{*}{\rotatebox[origin=c]{90}{Detector-free}}
 & EfficientLoFTR & 155 & 3879.7 & 0.182 & 5.507 \\
 & & MatchAnything-EfficientLoFTR & 155 & 3700.9 & 0.186 & 5.377 \\
 & & LoFTR & 155 & 5944.4 & 0.233 & 4.293 \\
 & & XoFTR & 155 & \textbf{8571.5} & 0.320 & 3.123 \\
\bottomrule
\end{tabular}%
}
\end{table*}

\subsection{Crop-wise Bundle Adjustment Runtime}
\label{sec:supp_runtime}

Table~\ref{tab:runtime} reports the local BA runtime for the crop sizes and
strides considered in the main experiments. Increasing the crop stride reduces
the number of processed regions and consequently produces substantial runtime
savings across all three scenes. The effect becomes particularly important for
the larger Toulouse sequence, where dense crop-wise processing is expensive:
the $1024\times1024$ configuration with stride $1024$ exceeded $24$ hours,
whereas increasing the stride to $8192$ reduces the measured BA time to
$63.6$ minutes.

These results further motivate spatially sparse local BA. Importantly, the
reported times use the efficient SAT-BA implementation;
the computational benefit of sparse processing can therefore be larger for
more expensive BA pipelines.

\begin{table}[t]
\centering
\small
\caption{
\textbf{Crop-wise bundle adjustment runtime.}
Runtime in minutes for different crop sizes and strides using
SAT-BA. Toulouse with $1024^2$ crops and
stride $1024$ exceeded $24$ hours. ``--'' denotes configurations that were
not evaluated.
}
\label{tab:runtime}
\begin{tabular}{llcccc}
\toprule
\textbf{Scene} &
\textbf{Crop} &
\multicolumn{4}{c}{\textbf{Stride (BA time, min)}} \\
\cmidrule(lr){3-6}
&&1024&2048&4096&8192\\
\midrule
\multirow{2}{*}{Paris}
&1024&379.8&103.2&27.0&\textbf{7.2}\\
&2048&--&186.6&50.9&\textbf{15.2}\\
\midrule
\multirow{2}{*}{Strasbourg}
&1024&257&58.37&17.27&\textbf{3.77}\\
&2048&--&87.1&25.5&\textbf{5.2}\\
\midrule
\multirow{2}{*}{Toulouse}
&1024&--&911.2&235.1&\textbf{63.6}\\
&2048&--&1439.9&384.3&\textbf{93.7}\\
\bottomrule
\end{tabular}
\end{table}

\subsection{Sensitivity to Gauge Sampling}
\label{sec:supp_gauge_samples}

We additionally evaluate the sensitivity of gauge correction to the number of
3D samples used to compare neighboring crop solutions. Table~\ref{tab:gauge_sample_ablation}
reports the held-out reprojection error for sample counts from $300$ to
$3{,}000$, while keeping the product-level RPC fitting grid fixed at
$5\times5\times5$.

The results are highly stable across the evaluated range. On Paris, the median
remains $0.44$ pixels and the P95 varies only from $1.46$ to $1.42$ pixels.
Similarly, on Toulouse, the median remains $0.61$ pixels and the P95 changes
only from $2.22$ to $2.19$ pixels. Gauge estimation therefore does not require
dense 3D sampling, and we use $300$ samples in the main experiments to limit
computational cost.

\begin{table}[t]
    \centering
    \small
    \caption{
        \textbf{Sensitivity to the number of gauge samples.}
        Held-out reprojection error when varying the number of 3D samples used
        for gauge correction. The RPC fitting grid is fixed at
        $5\times5\times5$. Errors are in pixels; lower is better.
    }
    \label{tab:gauge_sample_ablation}
    \begin{tabular}{lrcc}
    \toprule
    Scene & Samples/crop & Median $\downarrow$ & P95 $\downarrow$ \\
    \midrule
    \multirow{5}{*}{Paris} & 300 & 0.43 & 1.38 \\
     & 500 & 0.43 & 1.38 \\
     & 1,000 & 0.43 & 1.38 \\
     & 2,000 & 0.43 & 1.38 \\
     & 3,000 & 0.43 & 1.38 \\
    \midrule
    \multirow{5}{*}{Toulouse} & 300 & 0.59 & 1.76 \\
     & 500 & 0.59 & 1.76 \\
     & 1,000 & 0.59 & 1.76 \\
     & 2,000 & 0.59 & 1.76 \\
     & 3,000 & 0.59 & 1.76 \\
    \bottomrule
    \end{tabular}
\end{table}


\subsection{Gauge Alignment and Spatial Coverage}
\label{sec:supp_gauge_coverage}

We further analyze the sensitivity of gauge alignment to the robust loss and to variations in product overlap across the scene. Table~\ref{tab:composed_checkerboard_point_transfer_intersection} reports held-out reprojection errors within the common intersection of all product footprints, which is the evaluation region used in the main paper. We compare $L_1$ and $L_2$ losses for the neighbor-consistency term of the gauge optimization. Both losses produce nearly identical results across all three scenes, indicating that gauge alignment is largely insensitive to this choice. We therefore use the $L_1$ formulation in the main experiments.

Table~\ref{tab:composed_checkerboard_point_transfer_full_product} extends the evaluation to the full product footprints. In this setting, local crop groups may contain different subsets of products and are therefore constrained by different acquisition geometries. Strasbourg is unchanged because its products share the same footprint, while Paris remains nearly identical to the common-intersection evaluation. Toulouse exhibits a larger degradation, with the overall fitted-RPC median increasing from $0.59$ pixels within the common intersection to $0.65$ pixels over the full footprint using the $L_1$ gauge loss. Nevertheless, the fitted RPCs remain substantially more accurate than the original RPCs and retain sub-pixel median error over the full Toulouse region. These results suggest that the proposed gauge correction remains effective under varying product overlap, although spatial consistency becomes more challenging when neighboring local BAs contain different product subsets.

\begin{table*}[t]
\centering
\caption{
\textbf{Held-out reprojection error results over the intersection of all product footprints.}
The original, uncorrected RPC is composed with the crop-local BA rotation before gauge alignment and product-level RPC fitting.
The two fitted-RPC columns differ only in the $L_2$ or $L_1$ gauge-alignment loss.
Following Mari \textit{et al.}~\cite{satbav2}, points triangulated from two observations are reprojected into a held-out product.
Crop-local BA provides the geometric reference, retaining observations below $2\,\mathrm{px}$.
The crop scope is \emph{intersection-only}. $N$ is the number of evaluated observations. Errors are in pixels; lower is better. \vspace{-0.75em}
}
\label{tab:composed_checkerboard_point_transfer_intersection}
\resizebox{0.98\textwidth}{!}{%
\begin{tabular}{llc cc cc cc cc}
\toprule
& & &
\multicolumn{2}{c}{Original RPC} &
\multicolumn{2}{c}{Fitted RPC ($L_2$ gauge)} &
\multicolumn{2}{c}{Fitted RPC ($L_1$ gauge)} &
\multicolumn{2}{c}{Crop-local BA (reference)} \\
\cmidrule(lr){4-5}
\cmidrule(lr){6-7}
\cmidrule(lr){8-9}
\cmidrule(lr){10-11}
Scene & Product & (N)
& Median $\downarrow$ & P95 $\downarrow$
& Median $\downarrow$ & P95 $\downarrow$
& Median $\downarrow$ & P95 $\downarrow$
& Median & P95 \\
\midrule
Strasbourg
& 20220630-1032418 & 12,313
& 514.29 & 1024.35
& \textbf{0.69} & \textbf{1.78}
& \textbf{0.69} & \textbf{1.78}
& 0.65 & 1.67 \\
& 20220630-1033156 & 11,868
& 98.00 & 198.21
& \textbf{0.27} & \textbf{0.64}
& \textbf{0.27} & \textbf{0.64}
& 0.27 & 0.63 \\
& 20220630-1033266 & 13,023
& 84.42 & 181.92
& \textbf{0.34} & \textbf{0.78}
& \textbf{0.34} & \textbf{0.78}
& 0.33 & 0.76 \\
\cmidrule(lr){2-11}
& \textbf{Overall} & \textbf{37,204}
& 128.38 & 900.72
& \textbf{0.37} & \textbf{1.38}
& \textbf{0.37} & \textbf{1.38}
& 0.36 & 1.31 \\

\midrule

Paris
& 20220925-1102414 & 11,074
& 83.42 & 160.57
& \textbf{0.33} & \textbf{0.93}
& \textbf{0.33} & \textbf{0.93}
& 0.33 & 0.95 \\
& 20220925-1102500 & 11,185
& 75.34 & 152.21
& \textbf{0.36} & \textbf{0.92}
& \textbf{0.36} & \textbf{0.92}
& 0.33 & 0.90 \\
& 20230503-1111180 & 7,401
& 1046.44 & 2279.81
& \textbf{0.74} & \textbf{1.93}
& \textbf{0.74} & \textbf{1.93}
& 0.71 & 1.75 \\
& 20230531-1055436 & 11,039
& 110.24 & 217.78
& \textbf{0.52} & \textbf{1.34}
& \textbf{0.52} & \textbf{1.34}
& 0.51 & 1.33 \\
& 20230531-1055516 & 1
& 124.05 & 124.05
& \textbf{0.71} & \textbf{0.71}
& \textbf{0.71} & \textbf{0.71}
& 0.68 & 0.68 \\
& 20230531-1055596 & 4
& 42.29 & 67.83
& \textbf{0.81} & \textbf{1.63}
& \textbf{0.81} & \textbf{1.63}
& 0.70 & 1.64 \\
\cmidrule(lr){2-11}
& \textbf{Overall} & \textbf{40,704}
& 100.66 & 1588.89
& \textbf{0.43} & \textbf{1.38}
& \textbf{0.43} & \textbf{1.38}
& 0.41 & 1.35 \\

\midrule

Toulouse
& 20180827-1115160 & 5,107
& 910.67 & 3301.09
& \textbf{0.69} & \textbf{1.81}
& \textbf{0.69} & \textbf{1.81}
& 0.70 & 1.71 \\
& 20190222-1048236 & 7,375
& 704.48 & 2373.35
& \textbf{0.61} & \textbf{1.69}
& \textbf{0.61} & \textbf{1.69}
& 0.62 & 1.64 \\
& 20190704-1034428 & 2,733
& 1781.18 & 3005.67
& \textbf{0.77} & \textbf{1.92}
& \textbf{0.77} & \textbf{1.93}
& 0.73 & 1.72 \\
& 20200807-1056339 & 13,285
& 149.02 & 1459.26
& \textbf{0.48} & \textbf{1.46}
& \textbf{0.48} & \textbf{1.47}
& 0.49 & 1.40 \\
& 20201017-1100371 & 7,532
& 280.27 & 2283.71
& \textbf{0.52} & \textbf{1.65}
& \textbf{0.52} & \textbf{1.65}
& 0.52 & 1.47 \\
& 20210329-1056584 & 9,453
& 157.85 & 1097.55
& \textbf{0.66} & \textbf{1.89}
& \textbf{0.66} & \textbf{1.89}
& 0.67 & 1.72 \\
& 20220710-1057493 & 7,572
& 155.01 & 1224.18
& \textbf{0.69} & \textbf{1.89}
& \textbf{0.69} & \textbf{1.89}
& 0.67 & 1.72 \\
& 20230811-1054038 & 3
& 224.72 & 281.16
& \textbf{1.47} & \textbf{1.70}
& \textbf{1.47} & \textbf{1.70}
& 1.65 & 1.90 \\
& 20230908-1039151 & 1
& 348.77 & 348.77
& \textbf{0.61} & \textbf{0.61}
& \textbf{0.62} & \textbf{0.62}
& 0.63 & 0.63 \\
\cmidrule(lr){2-11}
& \textbf{Overall} & \textbf{53,061}
& 275.46 & 2499.83
& \textbf{0.59} & \textbf{1.76}
& \textbf{0.59} & \textbf{1.76}
& 0.60 & 1.63 \\
\bottomrule
\end{tabular}%
} \vspace{-0.25em}
\end{table*}

\begin{table*}[t]
\centering
\caption{
\textbf{Held-out reprojection error using the entire unit of product footprint.}
The original, uncorrected RPC is composed with the crop-local BA rotation before gauge alignment and product-level RPC fitting.
The two fitted-RPC columns differ only in the $L_2$ or $L_1$ gauge-alignment loss.
Following Mari \textit{et al.}~\cite{satbav2}, points triangulated from two observations are reprojected into a held-out product.
Crop-local BA provides the geometric reference, retaining observations below $2\,\mathrm{px}$.
The crop scope is \emph{full product}. $N$ is the number of evaluated observations. Errors are in pixels; lower is better. \vspace{-0.75em}
}
\label{tab:composed_checkerboard_point_transfer_full_product}
\resizebox{0.98\textwidth}{!}{%
\begin{tabular}{llc cc cc cc cc}
\toprule
& & &
\multicolumn{2}{c}{Original RPC} &
\multicolumn{2}{c}{Fitted RPC ($L_2$ gauge)} &
\multicolumn{2}{c}{Fitted RPC ($L_1$ gauge)} &
\multicolumn{2}{c}{Crop-local BA (reference)} \\
\cmidrule(lr){4-5}
\cmidrule(lr){6-7}
\cmidrule(lr){8-9}
\cmidrule(lr){10-11}
Scene & Product & (N)
& Median $\downarrow$ & P95 $\downarrow$
& Median $\downarrow$ & P95 $\downarrow$
& Median $\downarrow$ & P95 $\downarrow$
& Median & P95 \\
\midrule
Strasbourg
& 20220630-1032418 & 12,313
& 514.29 & 1024.35
& \textbf{0.69} & \textbf{1.78}
& \textbf{0.69} & \textbf{1.78}
& 0.65 & 1.67 \\
& 20220630-1033156 & 11,868
& 98.00 & 198.21
& \textbf{0.27} & \textbf{0.64}
& \textbf{0.27} & \textbf{0.64}
& 0.27 & 0.63 \\
& 20220630-1033266 & 13,023
& 84.42 & 181.92
& \textbf{0.34} & \textbf{0.78}
& \textbf{0.34} & \textbf{0.78}
& 0.33 & 0.76 \\
\cmidrule(lr){2-11}
& \textbf{Overall} & \textbf{37,204}
& 128.38 & 900.72
& \textbf{0.37} & \textbf{1.38}
& \textbf{0.37} & \textbf{1.38}
& 0.36 & 1.31 \\

\midrule

Paris
& 20220925-1102414 & 11,111
& 83.27 & 160.51
& \textbf{0.33} & \textbf{0.94}
& \textbf{0.33} & \textbf{0.94}
& 0.33 & 0.95 \\
& 20220925-1102500 & 11,217
& 75.10 & 152.18
& \textbf{0.36} & \textbf{0.93}
& \textbf{0.36} & \textbf{0.93}
& 0.33 & 0.90 \\
& 20230503-1111180 & 7,453
& 1044.04 & 2278.66
& \textbf{0.75} & \textbf{1.94}
& \textbf{0.75} & \textbf{1.94}
& 0.71 & 1.75 \\
& 20230531-1055436 & 11,039
& 110.24 & 217.78
& \textbf{0.52} & \textbf{1.33}
& \textbf{0.52} & \textbf{1.33}
& 0.51 & 1.33 \\
& 20230531-1055516 & 1
& 124.05 & 124.05
& \textbf{0.81} & \textbf{0.81}
& \textbf{0.81} & \textbf{0.81}
& 0.68 & 0.68 \\
& 20230531-1055596 & 163
& 32.30 & 83.17
& \textbf{0.47} & \textbf{1.60}
& \textbf{0.47} & \textbf{1.60}
& 0.50 & 1.59 \\
\cmidrule(lr){2-11}
& \textbf{Overall} & \textbf{40,984}
& 100.36 & 1586.01
& \textbf{0.43} & \textbf{1.38}
& \textbf{0.43} & \textbf{1.38}
& 0.41 & 1.36 \\

\midrule

Toulouse
& 20180827-1115160 & 16,271
& 1802.33 & 3901.38
& \textbf{1.52} & \textbf{3.91}
& \textbf{1.65} & \textbf{5.39}
& 0.67 & 1.70 \\
& 20190222-1048236 & 21,775
& 1235.22 & 2687.39
& \textbf{0.87} & \textbf{2.73}
& \textbf{0.70} & \textbf{2.12}
& 0.64 & 1.67 \\
& 20190704-1034428 & 7,504
& 3005.70 & 4351.81
& \textbf{0.78} & \textbf{2.67}
& \textbf{0.75} & \textbf{2.79}
& 0.65 & 1.66 \\
& 20200807-1056339 & 55,249
& 310.58 & 1153.77
& \textbf{1.10} & \textbf{2.99}
& \textbf{0.63} & \textbf{2.11}
& 0.54 & 1.56 \\
& 20201017-1100371 & 31,472
& 154.15 & 1809.20
& \textbf{0.91} & \textbf{2.85}
& \textbf{0.69} & \textbf{2.38}
& 0.59 & 1.63 \\
& 20210329-1056584 & 43,184
& 199.46 & 914.20
& \textbf{0.62} & \textbf{2.46}
& \textbf{0.60} & \textbf{2.42}
& 0.55 & 1.58 \\
& 20220710-1057493 & 39,777
& 236.25 & 721.72
& \textbf{0.60} & \textbf{2.28}
& \textbf{0.57} & \textbf{2.14}
& 0.53 & 1.55 \\
& 20230811-1054038 & 25,561
& 263.28 & 2275.68
& \textbf{0.64} & \textbf{2.76}
& \textbf{0.61} & \textbf{2.88}
& 0.55 & 1.61 \\
& 20230813-1039048 & 24,540
& 1743.07 & 3634.51
& \textbf{0.58} & \textbf{2.02}
& \textbf{0.53} & \textbf{1.84}
& 0.51 & 1.54 \\
& 20230821-1116298 & 24,766
& 303.70 & 1261.98
& \textbf{0.94} & \textbf{3.18}
& \textbf{0.74} & \textbf{3.67}
& 0.63 & 1.67 \\
& 20230908-1039151 & 26,739
& 1705.06 & 3623.88
& \textbf{0.61} & \textbf{2.07}
& \textbf{0.57} & \textbf{1.96}
& 0.53 & 1.53 \\
\cmidrule(lr){2-11}
& \textbf{Overall} & \textbf{316,838}
& 367.59 & 3164.88
& \textbf{0.79} & \textbf{2.81}
& \textbf{0.65} & \textbf{2.68}
& 0.56 & 1.60 \\
\bottomrule
\end{tabular}%
} \vspace{-1em}
\end{table*}

%% file: main.bib
@article{grodecki2003block,
  title={Block adjustment of high-resolution satellite images described by rational polynomials},
  author={Grodecki, Jacek and Dial, Gene},
  journal={Photogrammetric Engineering \& Remote Sensing},
  volume={69},
  number={1},
  pages={59--68},
  year={2003}
}

@article{fraser2005bias,
  title={Bias-compensated RPCs for sensor orientation of high-resolution satellite imagery},
  author={Fraser, Clive S. and Hanley, H. Bryan},
  journal={Photogrammetric Engineering \& Remote Sensing},
  volume={71},
  number={8},
  pages={909--915},
  year={2005}
}

@article{poli2013block,
  title={Block adjustment of satellite images described by rational polynomial functions},
  author={Poli, Daniela and Remondino, Fabio and Angiuli, Emanuele and Agugiaro, Giorgio},
  journal={ISPRS Journal of Photogrammetry and Remote Sensing},
  volume={88},
  pages={27--36},
  year={2013},
  publisher={Elsevier}
}

@article{ling2020matching,
  title={Matching Confidence Constrained Bundle Adjustment for Multi-View High-Resolution Satellite Images},
  author={Ling, Xiao and Huang, Xu and Zhang, Yongjun and Zhou, Gang},
  journal={Remote Sensing},
  volume={12},
  number={1},
  pages={20},
  year={2020},
  publisher={MDPI}
}

@article{ling2021unified,
  title={A Unified Framework of Bundle Adjustment and Feature Matching for High-Resolution Satellite Images},
  author={Ling, Xiao and Huang, Xu and Qin, Rongjun},
  journal={Photogrammetric Engineering \& Remote Sensing},
  volume={87},
  number={7},
  pages={485--490},
  year={2021}
}

@inproceedings{dangelo2012dsm,
  title={DSM based orientation of large stereo satellite image blocks},
  author={D'Angelo, Pablo},
  booktitle={International Archives of the Photogrammetry, Remote Sensing and Spatial Information Sciences},
  volume={XXXIX-B1},
  pages={209--214},
  year={2012}
}

@article{tao2001sensor,
  title   = {A comprehensive study of the rational function model for photogrammetric processing},
  author  = {Tao, C. Vincent and Hu, Yong},
  journal = {Photogrammetric Engineering \& Remote Sensing},
  volume  = {67},
  number  = {12},
  pages   = {1347--1357},
  year    = {2001},
  url     = {https://www.asprs.org/wp-content/uploads/pers/2001journal/december/2001_dec_1347-1357.pdf}
}

@article{tong2010bias,
  title={Bias-corrected rational polynomial coefficients for high accuracy geo-positioning of QuickBird stereo imagery},
  author={Tong, Xiaohua and Liu, Shijie and Weng, Qihao},
  journal={ISPRS Journal of Photogrammetry and Remote Sensing},
  volume={65},
  number={2},
  pages={218--226},
  year={2010},
  publisher={Elsevier}
}

@article{xiong2009generic,
  title={A generic method for RPC refinement using ground control information},
  author={Xiong, Zhen and Zhang, Yun},
  journal={Photogrammetric Engineering \& Remote Sensing},
  volume={75},
  number={9},
  pages={1083--1092},
  year={2009},
  publisher={American Society for Photogrammetry and Remote Sensing}
}

@article{cao2019bundle,
  title={Bundle adjustment of satellite images based on an equivalent geometric sensor model with digital elevation model},
  author={Cao, Hui and Tao, Pengjie and Li, Haihong and Shi, Jun},
  journal={ISPRS Journal of Photogrammetry and Remote Sensing},
  volume={156},
  pages={169--183},
  year={2019},
  publisher={Elsevier}
}

@article{wohlfeil2012fully,
  title={Fully automated generation of accurate digital surface models with sub-meter resolution from satellite imagery},
  author={Wohlfeil, Jurgen and Hirschm{\"u}ller, Heiko and Piltz, Bj{\"o}rn and B{\"o}rner, Anko and Suppa, Michael},
  journal={The International Archives of the Photogrammetry, Remote Sensing and Spatial Information Sciences},
  volume={39},
  pages={75--80},
  year={2012},
  publisher={Copernicus GmbH}
}

@article{gong2017relative,
  title={Relative orientation and modified piecewise epipolar resampling for high resolution satellite images},
  author={Gong, K and Fritsch, D},
  journal={The International Archives of the Photogrammetry, Remote Sensing and Spatial Information Sciences},
  volume={42},
  pages={579--586},
  year={2017},
  publisher={Copernicus GmbH}
}

@article{ban2024rational,
  title={Rational-function-model-based rigorous bundle adjustment for improving the relative geometric positioning accuracy of multiple Korea Multi-Purpose Satellite-3A images},
  author={Ban, Seunghwan and Kim, Taejung},
  journal={Remote Sensing},
  volume={16},
  number={16},
  pages={2890},
  year={2024},
  publisher={MDPI}
}

@inproceedings{zhang2019leveraging,
  title={Leveraging vision reconstruction pipelines for satellite imagery},
  author={Zhang, Kai and Snavely, Noah and Sun, Jin},
  booktitle={Proceedings of the IEEE/CVF International Conference on Computer Vision Workshops},
  pages={0--0},
  year={2019}
}

@article{rupnik2016refined,
  title={Refined satellite image orientation in the free open-source photogrammetric tools Apero/Micmac},
  author={Rupnik, E and Deseilligny, M Pierrot and Delorme, Arthur and Klinger, Yann},
  journal={ISPRS Annals of the Photogrammetry},
  pages={83--90},
  year={2016}
}

@article{beyer2018ames,
  title={The Ames Stereo Pipeline: NASA's open source software for deriving and processing terrain data},
  author={Beyer, Ross A and Alexandrov, Oleg and McMichael, Scott},
  journal={Earth and Space Science},
  volume={5},
  number={9},
  pages={537--548},
  year={2018},
  publisher={Wiley Online Library}
}

@inproceedings{triggs1999bundle,
  title={Bundle adjustment—a modern synthesis},
  author={Triggs, Bill and McLauchlan, Philip F and Hartley, Richard I and Fitzgibbon, Andrew W},
  booktitle={International workshop on vision algorithms},
  pages={298--372},
  year={1999},
  organization={Springer}
}

@inproceedings{schonberger2016pixelwise,
  title={Pixelwise view selection for unstructured multi-view stereo},
  author={Sch{\"o}nberger, Johannes L and Zheng, Enliang and Frahm, Jan-Michael and Pollefeys, Marc},
  booktitle={European conference on computer vision},
  pages={501--518},
  year={2016},
  organization={Springer}
}

@inproceedings{schoenberger2016sfm,
  title={Structure-from-motion revisited},
  author={Sch{\"o}nberger, Johannes Lutz and Frahm, Jan-Michael},
  booktitle={Proceedings of the IEEE Conference on Computer Vision and Pattern Recognition},
  pages={4104--4113},
  year={2016}
}

@article{aati2020optimization,
  title={Optimization of optical image geometric modeling, application to topography extraction and topographic change measurements using PlanetScope and SkySat imagery},
  author={Aati, Saif and Avouac, Jean-Philippe},
  journal={Remote Sensing},
  volume={12},
  number={20},
  pages={3418},
  year={2020}
}

@inproceedings{leotta2019urban,
  title={Urban semantic 3D reconstruction from multiview satellite imagery},
  author={Leotta, Matthew J and Long, Chengjiang and Jacquet, Bastien and Zins, Matthieu and Lipsa, Dan and Shan, Jie and Xu, Bo and Li, Zhixin and Zhang, Xu and Chang, Shih-Fu and others},
  booktitle={Proceedings of the IEEE/CVF Conference on Computer Vision and Pattern Recognition Workshops},
  pages={0--0},
  year={2019}
}

@article{brovelli2008accuracy,
  title={Accuracy assessment of high resolution satellite imagery orientation by leave-one-out method},
  author={Brovelli, Maria Antonia and Crespi, Mattia and Fratarcangeli, Francesca and Giannone, Francesca and Realini, Eugenio},
  journal={ISPRS Journal of Photogrammetry and Remote Sensing},
  volume={63},
  number={4},
  pages={427--440},
  year={2008},
  publisher={Elsevier}
}

@article{irschara2010towards,
  title={Towards Fully Automatic Photogrammetric Reconstruction Using Digital Images Taken From UAVs},
  author={Irschara, Arnold and Kaufmann, Viktor and Klopschitz, Manfred and Bischof, Horst and Leberl, Franz},
  journal={The International Archives of the Photogrammetry, Remote Sensing and Spatial Information Sciences},
  volume={38},
  number={7A},
  pages={65--70},
  year={2010},
  publisher={International Society for Photogrammetry and Remote Sensing}
}

@inproceedings{bosch2019semantic,
  title={Semantic stereo for incidental satellite images},
  author={Bosch, Marc and Foster, Kevin and Christie, Gordon and Wang, Sean and Hager, Gregory D and Brown, Myron},
  booktitle={2019 IEEE Winter Conference on Applications of Computer Vision (WACV)},
  pages={1524--1532},
  year={2019}
}

@article{lesaux20192019,
  title={2019 data fusion contest [technical committees]},
  author={Le Saux, Bertrand and Yokoya, Naoto and Hansch, Ronny and Brown, Myron and Hager, Greg},
  journal={IEEE Geoscience and Remote Sensing Magazine},
  volume={7},
  number={1},
  pages={103--105},
  year={2019},
  publisher={IEEE}
}

@misc{satbav2,
      title={Robust RPC Bundle Adjustment for Multi-Date Satellite Imagery with Season-Invariant Correspondences}, 
      author={Roger Marí and Elías Masquil and Xavier Bou and Thibaud Ehret and Gabriele Facciolo},
      year={2026},
      eprint={2607.26973},
      archivePrefix={arXiv},
      primaryClass={cs.CV},
      url={https://arxiv.org/abs/2607.26973}, 
}

@inproceedings{rpcfit,
  title={Robust rational polynomial camera modelling for SAR and pushbroom imaging},
  author={Akiki, Roland and Mar{\'\i}, Roger and De Franchis, Carlo and Morel, Jean-Michel and Facciolo, Gabriele},
  booktitle={2021 IEEE International Geoscience and Remote Sensing Symposium IGARSS},
  pages={7908--7911},
  year={2021},
  organization={IEEE}
}

@article{hu2004understanding,
  title={Understanding the rational function model: methods and applications},
  author={Hu, Yong and Tao, Vincent and Croitoru, Arie},
  journal={International Archives of Photogrammetry and Remote Sensing},
  volume={20},
  number={6},
  pages={119--124},
  year={2004}
}

@InProceedings{ba_1999,
author="Triggs, Bill
and McLauchlan, Philip F.
and Hartley, Richard I.
and Fitzgibbon, Andrew W.",
editor="Triggs, Bill
and Zisserman, Andrew
and Szeliski, Richard",
title="Bundle Adjustment --- A Modern Synthesis",
booktitle="Vision Algorithms: Theory and Practice",
year="2000",
publisher="Springer Berlin Heidelberg",
address="Berlin, Heidelberg",
pages="298--372",
isbn="978-3-540-44480-0"
}

@misc{copernicus_dem,
  author       = {{European Space Agency}},
  title        = {Copernicus DEM -- Global and European Digital Elevation Model},
  howpublished = {Copernicus Programme},
  doi          = {10.5270/ESA-c5d3d65},
  year         = {2021}
}

@inproceedings{huang2019multiview,
  title     = {Multi-View Large-Scale Bundle Adjustment Method for High-Resolution Satellite Images},
  author    = {Huang, Xu and Qin, Rongjun},
  booktitle = {Proceedings of the ASPRS Annual Conference},
  year      = {2019}
}

@article{noh2018automatic,
  title={Automatic relative RPC image model bias compensation through hierarchical image matching for improving DEM quality},
  author={Noh, Myoung-Jong and Howat, Ian M},
  journal={ISPRS journal of photogrammetry and remote sensing},
  volume={136},
  pages={120--133},
  year={2018},
  publisher={Elsevier}
}


%% file: matchers_refs.bib
@article{lowe2004distinctive,
  title={Distinctive image features from scale-invariant keypoints},
  author={Lowe, David G},
  journal={International journal of computer vision},
  volume={60},
  number={2},
  pages={91--110},
  year={2004},
  publisher={Springer}
}


%% file: our_refs.bib
@article{mari2021generic,
  title={A generic bundle adjustment methodology for indirect RPC model refinement of satellite imagery},
  author={Mar{\'\i}, Roger and de Franchis, Carlo and Meinhardt-Llopis, Enric and Anger, J{\'e}r{\'e}my and Facciolo, Gabriele},
  journal={Image Processing On Line},
  volume={11},
  pages={344--373},
  year={2021}
}

@inproceedings{mari2019bundle,
  title={To bundle adjust or not: A comparison of relative geolocation correction strategies for satellite multi-view stereo},
  author={Mar{\'\i}, Roger and de Franchis, Carlo and Meinhardt-Llopis, Enric and Facciolo, Gabriele},
  booktitle={Proceedings of the IEEE/CVF International Conference on Computer Vision Workshops},
  pages={0--0},
  year={2019}
}

@article{masquil2026diachronic,
  title={Diachronic Stereo Matching for Multi-Date Satellite Imagery},
  author={Masquil, El{\'\i}as and Aira, Luca Savant and Mar{\'\i}, Roger and Ehret, Thibaud and Mus{\'e}, Pablo and Facciolo, Gabriele},
  journal={arXiv preprint arXiv:2601.22808},
  year={2026}
}
